\documentclass[10pt,twocolumn,letterpaper]{article}

\usepackage[pagenumbers]{cvpr}

\newcommand{\blue}[1]{{\color{black}#1}}
\newcommand{\benchmarktaskcount}{115}

\usepackage{array}
\usepackage{colortbl}
\usepackage{multirow}
\definecolor{tableheader}{HTML}{EAF0F4}
\definecolor{tablerow}{HTML}{F7F9FB}

\definecolor{cvprblue}{rgb}{0.21,0.49,0.74}
\usepackage[pagebackref,breaklinks,colorlinks,allcolors=black]{hyperref}

\def\confName{CVPR}
\def\confYear{2027}

\title{FrontierAnimation: Benchmarking the Limits of\\
Coding Agents on Complex 2D and 3D Animation Tasks}

\author{%
  Qihang Peng\textsuperscript{1,2*}\quad
  Jiawen Qian\textsuperscript{2,3*}\quad
  Chunjiang Ge\textsuperscript{2}\quad
  Yuchong Sun\textsuperscript{2}\quad
  Chenye Yang\textsuperscript{4}\quad
  Dian Zheng\textsuperscript{1}\\
  Xuhong Huang\textsuperscript{2,4*}\quad
  Hang Zhang\textsuperscript{2}\quad
  Shuai Bai\textsuperscript{2}\quad
  Que Shen\textsuperscript{2}\quad
  Dayiheng Liu\textsuperscript{2\textdagger}\quad
  Hongsheng Li\textsuperscript{1\textdagger}\\[4pt]
  \small \textsuperscript{1}CUHK MMLab\quad
  \textsuperscript{2}Alibaba Token Hub, Alibaba Group\\
  \small \textsuperscript{3}Beijing University of Posts and Telecommunications\quad
  \textsuperscript{4}University of Hong Kong%
}

\begin{document}
\twocolumn[{
\renewcommand\twocolumn[1][]{#1}%
\maketitle
\begin{center}
    \centering
    \captionsetup{type=figure}
    \includegraphics[width=\textwidth]{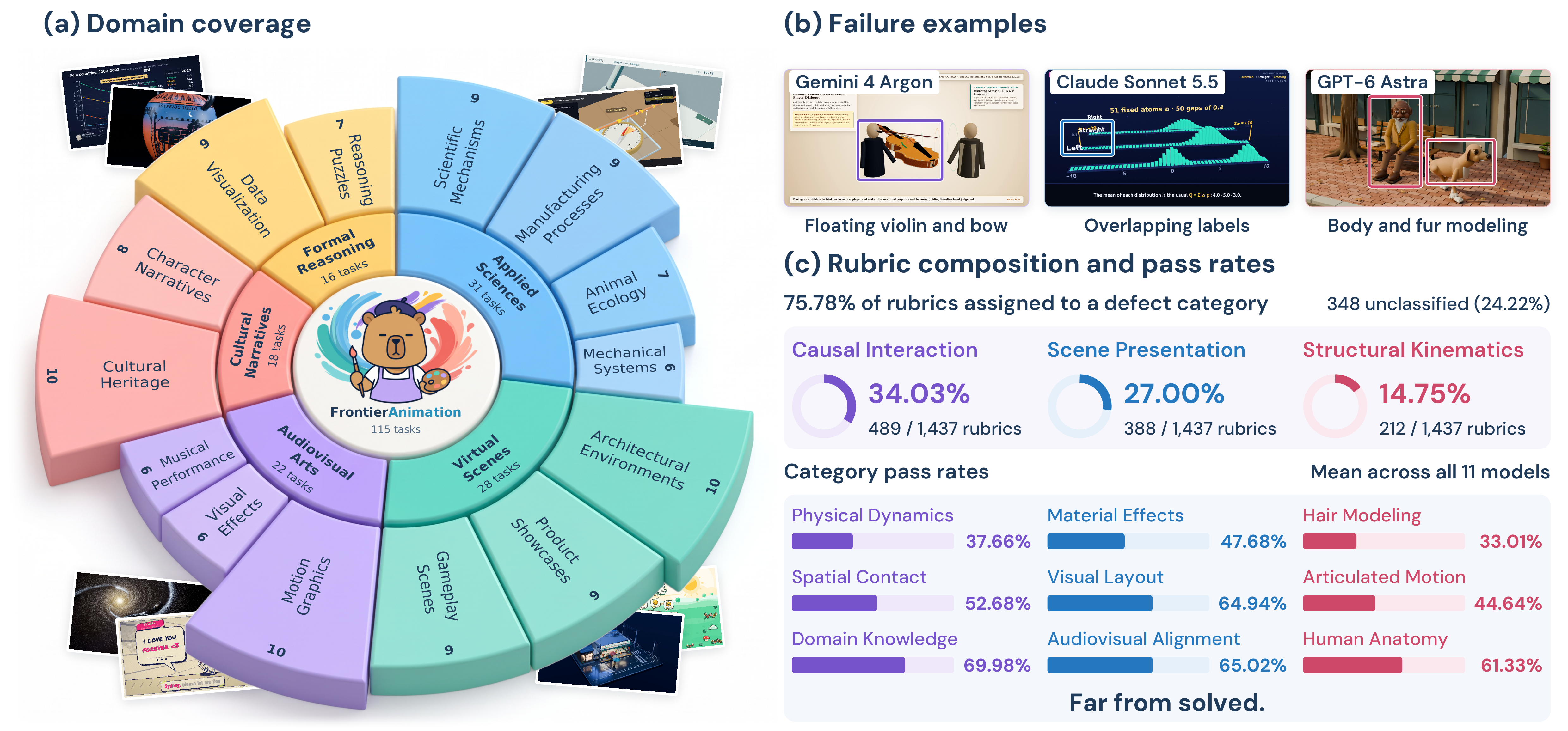}
    \captionof{figure}{\textbf{FrontierAnimation combines broad application coverage with fine-grained capability diagnosis.}
    \textbf{(a)} Coverage of \benchmarktaskcount{} tasks across fourteen application domains, with representative outputs.
    \textbf{(b)} Examples of spatial contact, visual layout, and body modeling failures.
    \textbf{(c)} Rubric composition and eleven-model mean pass rates across nine diagnostic categories.}
    \label{fig:overview}
\end{center}
}]
\makeatletter
\begingroup
\renewcommand{\thefootnote}{\fnsymbol{footnote}}
\renewcommand{\@makefntext}[1]{\noindent\@makefnmark\,#1}
\footnotetext[1]{Work done during an internship at Alibaba Token Hub, Alibaba Group.}
\footnotetext[2]{Corresponding authors.}
\endgroup
\makeatother
\begin{abstract}
Coding agents create editable animations via iterative code-render-inspect loops, yet sustaining coherent structural, causal, and cross-modal relations over time remains challenging.
We introduce \textbf{FrontierAnimation}, the first comprehensive animation generation benchmark tailored to models' empirical weaknesses, unifying \benchmarktaskcount{} event- and fact-grounded 2D and 3D tasks across fourteen domains, four rendering stacks, three specification-first instruction levels, and multimodal inputs.
Cross-model filtering yields $1{,}437$ binary criteria partitioning nine diagnostic categories across structural kinematics, causal interaction, and scene presentation.
Our evaluation pairs prerequisite-gated rubric judging with anchored visual quality grading, grounding decisions in visual and audio evidence and inspection of code and project state.
Across $1{,}265$ deliverables from eleven frontier agents, Claude Opus~5.5 leads with an overall score of $70.1$ out of $100$, yet passes only $47.3\%$ of the Physical Dynamics criteria, where even the strongest model reaches just $50.2\%$.
Substantial gaps persist across all nine diagnostic categories, showing that these targeted weaknesses pose formidable challenges to code-driven video generation.
Human evaluation confirms reliable model comparison, with rubric and overall scores exactly reproducing the human model ranking.
\end{abstract}
\section{Introduction}
\label{sec:intro}

While video diffusion models synthesize realistic clips~\cite{ho2022videodiffusion,yang2025cogvideox}, workflows across scientific explanation, data storytelling, and character animation demand explicit, editable control over scene structure, timing, and causal logic.
Multimodal coding agents address this need by recasting animation authoring as an iterative \emph{code-render-inspect} loop over executable 2D and 3D programs~\cite{diao2026vibevideobench,fang2026blenderworld,yin2026vision}.
Yet visually plausible frames do not guarantee a faithful animation: generated programs frequently place requested entities on screen with clean aesthetics while violating \emph{structural, causal, or cross-modal relationships over time}, yielding hovering violin bows, lost prop contact, detached hair, overlapping labels, or charts contradicting source data.

Existing benchmarks leave key gaps in diagnosing such failures under iterative agentic workflows.
Code2Video-Compass~\cite{chen2026code2videocompass} evaluates multi-condition web synthesis in a single API call without execution feedback or repair, leaving visual self-correction untested.
VibeVideoBench~\cite{diao2026vibevideobench} spans open-toolchain audiovisual tasks and evaluates delivery, requirement fulfillment, and quality; however, it organizes tasks by content genre and presentation form, checks source projects for file presence rather than internal state, and centers its failure taxonomy on non-delivery rather than recurring animation defects.
BlenderWorld~\cite{fang2026blenderworld} inspects internal project structure for 3D creation in Blender, but does not span animation across 2D and 3D toolchains.
Diagnosing where coding agents break down therefore requires iterative authoring across rendering stacks paired with a shared taxonomy of structural, causal, and cross-modal defects.

To bridge these gaps, we introduce \textbf{FrontierAnimation} (Figure~\ref{fig:overview}), a benchmark targeting models' recurring animation weaknesses through \benchmarktaskcount{} open-ended tasks ($40$ 2D and $75$ 3D) across five macro-domains and fourteen application domains in Blender, Three.js, Remotion, and HyperFrames.
To curb template memorization and truncated dynamics, scenarios combine \emph{event-complete visual grounding} from real-world videos with \emph{fact-ledger grounding} from verified domain sources, preserving preconditions, continuous transitions, and quantitative laws without exposing source code.
A specification-first pipeline fixes core entities and causal invariants before verbalizing instructions across three specificity levels alongside text, image, video, audio, and structured-file inputs, decoupling planning autonomy from execution precision.
Cross-model filtering prunes saturated tasks and criteria, yielding $1{,}437$ binary criteria targeting nine diagnostic categories across structural kinematics, causal interaction, and scene presentation.

Because visual polish can mask broken temporal logic, our evaluation pairs \emph{prerequisite-gated hierarchical rubrics} with \emph{anchored general quality grading} over each submitted video and source project.
A frozen pipeline compiles multi-granular visual views, timestamped audio logs, and deterministically inspected code and project state for centralized multimodal judging, verifying non-perceptual data bindings while keeping rendered media authoritative for runtime behavior.
Modeling intra-task dependencies as a lower-tier DAG across Basic, Advanced, and Expert tiers blocks vacuous credit when foundational steps fail and separates intrinsic errors from prerequisite-blocked losses under fixed tier budgets.
In parallel, general production quality is graded across seven visual dimensions by pairing earned accomplishment anchors with cited defect ceilings, contributing equally with rubric fulfillment to the overall score.

Across $1{,}265$ deliverables from eleven frontier coding agents, Claude Opus~5.5 leads with an overall score of $70.1$ out of $100$, ahead of Claude Sonnet~5.5 ($68.6$) and GPT-6 Astra ($66.9$), leaving substantial headroom.
Every model scores higher on general quality than on rubric fulfillment, with an $18.2$-point mean gap showing that polished visuals routinely coexist with unmet relational constraints.
Fine-grained profiles separate shared bottlenecks such as Physical Dynamics ($37.7\%$ mean; $50.2\%$ best) from wide model divides in Hair Modeling ($0.0\%$ to $78.9\%$), Spatial Contact, and Human Anatomy.
Token budgets, API costs, and self-review frequency also decouple from quality: visual checks can fix local poses yet miss whole-body coordination when diagnosis or multi-step editing falls short.
Human evaluation over $698$ pairwise comparisons validates our protocol ($83.7\%$ agreement), with rubric and overall scores exactly reproducing the human model ranking ($\rho=1.000$).

Our contributions are fourfold:
\textbf{(1)} We introduce FrontierAnimation, a benchmark of \benchmarktaskcount{} 2D and 3D animation tasks across fourteen domains and four rendering stacks, structured around nine empirically identified diagnostic categories of kinematic, causal, and presentation failures.
\textbf{(2)} We develop a shortcut-resistant construction pipeline combining event-complete and fact-ledger grounding, specification-first multimodal conditioning, and cross-model pilot filtering to focus evaluation on unresolved bottlenecks.
\textbf{(3)} We design an evidence-grounded evaluation protocol over $1{,}437$ binary criteria across visual, audio, and project-state evidence, using DAG prerequisite gating and anchored visual grading to diagnose execution breakdowns in strong alignment with human preferences.
\textbf{(4)} Benchmarking eleven frontier coding agents across accuracy, cost, and tool-use trajectories exposes a persistent gap between visual polish and relational faithfulness, highlighting physical dynamics, coordinated motion, and multi-step self-repair as key open challenges for future research.
\section{Related Work}
\label{sec:related_work}

\subsection{Agentic Video Generation}
\label{sec:rw_agentic}

\noindent\textbf{Code-rendering backends.}
Multimodal agents synthesize executable animation programs across web graphics, Manim, and Blender, refining outputs through visual or constraint feedback.
For 2D motion and educational videos, LogoMotion~\cite{liu2025logomotion} visually repairs logo animation scripts, MoVer~\cite{ma2025mover} verifies spatiotemporal motion constraints, and Code2Video~\cite{chen2025code2video} coordinates planning, coding, and critique agents.
For 3D scenes, BlenderAlchemy~\cite{huang2024blenderalchemy} searches over visually guided edits, Kubrick~\cite{he2024kubrick} orchestrates multi-agent Blender scripting, and VIGA~\cite{yin2026vision} interleaves code synthesis, rendering, and inspection.
While programmatic backends afford explicit scene and timeline control, delivered outputs still frequently violate intended kinematic, causal, and visual layout relationships over time.

\noindent\textbf{Diffusion-based backends.}
Complementary frameworks use language models to plan scenes, layouts, or multi-stage pipelines over learned video generators, including VideoDirectorGPT~\cite{lin2023videodirectorgpt}, Mora~\cite{yuan2024mora}, and verification-driven GenMAC~\cite{huang2026genmac}, while hybrid systems such as VideoCoCo~\cite{li2026videococo} refine programmatic Blender drafts with generative video editors.
Unlike pixel-space generation, we target editable programmatic authoring where both rendered audiovisual behavior and source project state can be directly verified.

\subsection{Benchmarks for Agentic Video Generation}
\label{sec:rw_benchmarks}

Existing benchmarks evaluate complementary aspects of programmatic visual generation.
Domain-specific suites target educational videos~\cite{chen2025code2video}, brand animations~\cite{artificialanalysis2026code2videoaa}, web motion reconstruction~\cite{ji2026animation2code}, procedural 3D modeling or editing~\cite{gao2026codebench,gu2025blendergym}, real-world video-to-Blender reconstruction~\cite{tang2026bvb}, and reference-conditioned web development~\cite{wang2026refcraft}, alongside pixel-video benchmarks for temporal, compositional, and physical fidelity~\cite{feng2024tcbench,sun2025t2vcompbench,meng2024phygenbench}.
Closest to our setting, Code2Video-Compass~\cite{chen2026code2videocompass} organizes multi-condition web synthesis by motion-design subtypes and state-dependency complexity primarily under single-call generation, pairing operational delivery metrics with holistic VLM ratings rather than iterative agentic evaluation.
VibeVideoBench~\cite{diao2026vibevideobench} categorizes open-toolchain audiovisual tasks by content genre and presentation form, scoring outputs via delivery checks, requirement-traced rubrics, and task-anchored VLM quality ratings while analyzing delivery failures and self-check counts. Its source-project checks concern file presence, whereas BlenderWorld~\cite{fang2026blenderworld} inspects internal project state within Blender 3D creation.
FrontierAnimation complements these efforts by unifying four 2D and 3D rendering stacks under a nine-category animation failure taxonomy and coupling prerequisite-gated rubrics with anchored quality grading over visual, audio, and directly inspected project-state evidence.
\section{FrontierAnimation}
\label{sec:method}

\begin{figure*}[t]
    \centering
    \includegraphics[width=\textwidth]{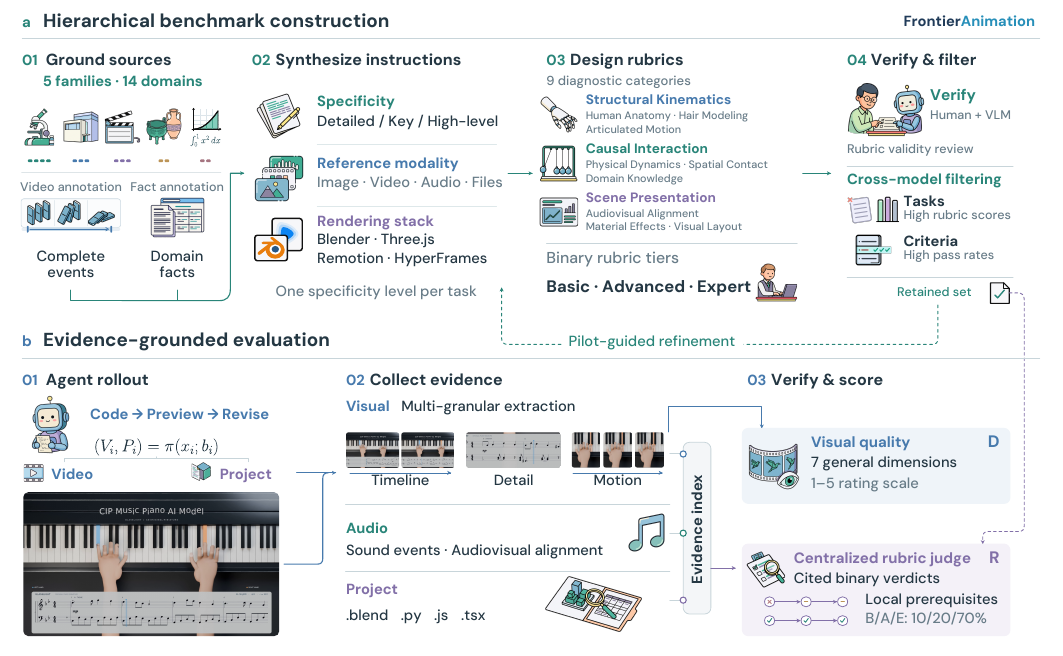}
    \caption{\textbf{Overview of FrontierAnimation construction and evaluation.}
    \textbf{(a)} Grounded sources drive controllable instruction synthesis, three-tier diagnostic rubric design, and human/VLM review with cross-model filtering.
    \textbf{(b)} Coding agents iteratively generate $(V_i,P_i)$ with $\mathcal{K}_i$ withheld; indexed visual, audio, and project evidence grounds quality grading ($D_i$) and prerequisite-gated rubric judging ($R_i$).}
    \label{fig:construction_evaluation}
\end{figure*}

\textbf{FrontierAnimation} unifies \benchmarktaskcount{} open-ended animation tasks ($40$ 2D and $75$ 3D) specifically curated to expose the empirical bottlenecks of frontier coding agents rather than testing memorized templates or isolated static scenes.
As shown in Figure~\ref{fig:construction_evaluation}(a), our construction pipeline pairs an open-solution agentic formulation (Section~\ref{sec:task_formulation}) with shortcut-resistant event and fact grounding (Section~\ref{sec:source_curation}), specification-first multimodal conditioning that decouples planning autonomy from execution complexity (Section~\ref{sec:benchmark_construction}), and pilot-filtered three-tier rubrics spanning nine fine-grained diagnostic categories (Section~\ref{sec:rubric_design}).

\subsection{Task Formulation}
\label{sec:task_formulation}

Each 2D or 3D task $i$ pairs a rendering stack $b_i\in\mathcal{B}$ with input $x_i=(q_i,\mathcal{R}_i,\mathcal{F}_i)$ containing a natural-language instruction $q_i$, optional multimodal references $\mathcal{R}_i$ (image, video, or audio), and optional structured data or specification files $\mathcal{F}_i$.
Without access to the withheld rubric $\mathcal{K}_i=\{k_{ij}\}_{j=1}^{n_i}$, a coding agent $\pi$ iteratively writes code, renders, and visually inspects rendered intermediate outputs to submit
\begin{equation}
    (V_i,P_i)=\pi(x_i;b_i),
    \label{eq:task_input}
\end{equation}
comprising the rendered animation $V_i$ (with audio when applicable) and editable source project $P_i$.
Unlike pixel-level video reconstruction, $(x_i,b_i)$ defines an open solution space in which any implementation realizing the intended structures, causal transitions, and visual layouts is valid~\cite{wang2026refcraft,fang2026blenderworld}.

\subsection{Event- and Fact-Grounded Source Curation}
\label{sec:source_curation}

Naive task collection introduces systematic shortcuts: prompts invented purely from LLM priors gravitate toward memorized templates, whereas arbitrary short clips truncate preconditions and physical consequences.
To ensure balanced coverage across 2D and 3D tracks, candidate collection follows a predefined two-level domain hierarchy $d_i\in\mathcal{D}$ across five macro-domains and fourteen application domains.
Within this hierarchy, scenarios are anchored via two complementary paths: \emph{event-complete visual grounding} distills real-world videos and case studies into self-contained dynamic events preserving precondition, continuous transition, and physical outcome while withholding upstream scripts to prevent code copying; and \emph{fact-ledger grounding} compiles governing mechanisms and quantitative relations from authentic source materials prior to visual design, preventing surface terminology or decorative numbers from passing as valid domain reasoning.

\subsection{Controllable Instruction Synthesis}
\label{sec:benchmark_construction}

Directly prompting LLMs to author requests can cause mode collapse toward repetitive phrasing~\cite{wang2026refcraft}, whereas literal scene captions risk over-prescribing staging and suppressing agentic planning.
To translate grounded scenarios into controllable tasks $(x_i,b_i)$, we structure conditioning across \emph{instruction specificity}, \emph{reference modality}, and \emph{rendering stack}.
First, a specification-first design fixes each scenario's core entities and causal invariants before verbalizing $q_i$ at one of three specificity levels $\ell_i\in\{1,2,3\}$: Detailed specifications ($\ell_i=1$) prescribe scene attributes and action stages; Key constraints ($\ell_i=2$) fix essential entities and relations while leaving staging open; and High-level goals ($\ell_i=3$) state only target outcomes and indispensable invariants, modulating planning autonomy orthogonally to execution complexity as concise goals still demand multi-body or quantitative coordination.
Second, conditioning spans text-only ($\mathrm{T2V}$) and multimodal settings pairing $q_i$ with image ($\mathrm{I2V}$), video ($\mathrm{V2V}$), or audio references $\mathcal{R}_i$ and structured files $\mathcal{F}_i$ over 2D and 3D rendering stacks $b_i\in\mathcal{B}$ (Blender, Three.js, Remotion, and HyperFrames), where $q_i$ distinguishes binding structural, temporal, and quantitative constraints from open stylistic decisions.

\subsection{Diagnostic Taxonomy and Verifiable Rubrics}
\label{sec:rubric_design}

Visually polished frames can mask temporal and physical errors~\cite{ji2026animation2code,meng2024phygenbench}, while open-ended realization makes single-reference similarity insufficient~\cite{wang2026refcraft}.
Synthesizing recurring pilot bottlenecks, we organize nine diagnostic categories $\mathcal{C}$ into three capability clusters: \textbf{(1)~Structural Kinematics} (\emph{human anatomy}, \emph{hair modeling}, \emph{articulated motion}), governing anatomical topology, pose-consistent strand attachment, and continuous joint transitions; \textbf{(2)~Causal Interaction} (\emph{physical dynamics}, \emph{spatial contact}, \emph{domain knowledge}), enforcing momentum and deformation continuity, non-penetrating contact, and governing physical or mechanical laws; and \textbf{(3)~Scene Presentation} (\emph{audiovisual alignment}, \emph{material effects}, \emph{visual layout}), capturing sound-to-action timing, shader or particle effects, and the spatial arrangement and semantic correspondence of visual and textual scene elements.

Each retained task pairs a three-tier binary rubric $\mathcal{K}_i = \mathcal{K}_i^{\mathrm{B}} \mathbin{\dot{\cup}} \mathcal{K}_i^{\mathrm{A}} \mathbin{\dot{\cup}} \mathcal{K}_i^{\mathrm{E}}$ spanning \emph{Basic} (core entities and setup), \emph{Advanced} (causal processes and relations), and \emph{Expert} (fine spatiotemporal coordination) with item-specific \emph{permitted simplifications} and localized lower-tier prerequisites.
Because realistic events entangle multiple capabilities simultaneously, assigning each criterion $k_{ij}\in\mathcal{K}_i$ by its primary diagnostic focus to $\gamma_i(k_{ij})\in\mathcal{C}\cup\{\mathrm{other}\}$ partitions all criteria without overlap and defines task coverage
\begin{equation}
    \mathcal{C}_i = \{\gamma_i(k_{ij}) \mid j\in\{1,\dots,n_i\},\,\gamma_i(k_{ij})\in\mathcal{C}\},
    \label{eq:diagnostic_coverage}
\end{equation}
disentangling co-occurring bottlenecks within a single interaction without double counting.
Cross-model counterexample critique and human review, plus deterministic checks, verify phrasing, prerequisites, and permitted simplifications, while pilot scores guide two independent filters before freezing: removing tasks with consistently high aggregate rubric scores across models, and pruning individual criteria with high cross-model pass rates while preserving both tier coverage and prerequisite integrity.
\section{Evaluation Protocol}
\label{sec:evaluation}

With tasks and rubrics $\mathcal{K}_i$ established, evaluating an open-ended deliverable $(V_i,P_i)$ from Eq.~\eqref{eq:task_input} must capture both functional faithfulness and visual craft, as visual polish and relational accuracy can fail independently.
Building on rubric and quality evaluation in prior work~\cite{fang2026blenderworld,diao2026vibevideobench}, we extract a unified multimodal evidence catalog from $(V_i,P_i)$ and score each submission along two complementary axes: \textbf{task-specific rubric fulfillment} ($R_i$) via prerequisite-gated hierarchical judging and \textbf{general production quality} ($D_i$) via anchored visual grading of rendered outputs.

\subsection{Multimodal Evidence Grounding}
\label{sec:eval_evidence}

\noindent\textbf{Multi-granular extraction.}
No uniform frame sampling captures all spatiotemporal scales of an animation or verifies non-visual bindings from $\mathcal{F}_i$.
To decouple extraction from judging, a frozen pipeline builds an indexed multimodal catalog $\mathcal{E}_i=(\mathcal{E}_i^{\mathrm{vis}},\mathcal{E}_i^{\mathrm{aud}},\mathcal{E}_i^{\mathrm{eng}})$ from $(V_i,P_i)$.
Visual evidence $\mathcal{E}_i^{\mathrm{vis}}$ combines global timeline frames and endpoints for event localization, native-resolution views for fine spatial and typographic detail, and contiguous frame bursts for motion and contact transitions.
When applicable, $\mathcal{E}_i^{\mathrm{aud}}$ logs timestamped speech, music, effects, and coarse audiovisual alignment, while deterministic inspection of code and project state populates $\mathcal{E}_i^{\mathrm{eng}}$ from source files, data tables, and scene-graph states without re-rendering.

\noindent\textbf{Evidential scope.}
Without standalone channel scores, $\mathcal{E}_i$ supplies timestamp-indexed evidence for centralized judging: $\mathcal{E}_i^{\mathrm{eng}}$ verifies non-perceptual data bindings and asset provenance, whereas $\mathcal{E}_i^{\mathrm{vis}}$ and $\mathcal{E}_i^{\mathrm{aud}}$ remain authoritative for runtime behavior so unexecuted code cannot pass.

\subsection{Hierarchical Rubric Judging}
\label{sec:eval_rubrics}

\noindent\textbf{Centralized rubric judging.}
Given the tiered rubric $\mathcal{K}_i = \mathcal{K}_i^{\mathrm{B}} \mathbin{\dot{\cup}} \mathcal{K}_i^{\mathrm{A}} \mathbin{\dot{\cup}} \mathcal{K}_i^{\mathrm{E}}$ from Section~\ref{sec:rubric_design}, evaluation verifies whether the deliverable realizes each item's relational invariants within its permitted simplifications.
Unlike split programmatic/VLM tracks or separate scene-judge agents~\cite{fang2026blenderworld}, a centralized multimodal judge evaluates $\mathcal{K}_i$ jointly over $(x_i,\mathcal{K}_i,\mathcal{E}_i)$ and assigns cited binary verdicts $z_{ij}\in\{0,1\}$, distinguishing observed violations from achievements not demonstrated within the sampled evidence views.

\noindent\textbf{Prerequisite gating and tier budgets.}
Higher-tier refinements are vacuous when foundational execution fails, yet a global minimum gate caps the entire task score at its weakest aggregate component rather than localizing prerequisite failures.
We model intra-task prerequisites as a lower-tier DAG $\mathcal{G}_i=(\mathcal{K}_i,\mathcal{L}_i)$, linking $r\in\mathrm{Pa}_i(j)$ strictly from lower to higher tiers, and propagate effective verdicts $\tilde{z}_{ij}\in\{0,1\}$ in topological order:
\begin{equation}
    \tilde{z}_{ij} = z_{ij} \prod_{r\in\mathrm{Pa}_i(j)} \tilde{z}_{ir}, \qquad \prod_{\varnothing}=1.
    \label{eq:ancestral_gating}
\end{equation}
This recursion requires all transitive prerequisites of $k_{ij}$ to hold while keeping $(z_{ij},\tilde{z}_{ij})$ to separate \emph{intrinsic failures} ($z_{ij}=0$) from \emph{prerequisite-blocked losses} ($z_{ij}=1,\tilde{z}_{ij}=0$).
Non-empty tiers are then aggregated under fixed capability weights $(\alpha_{\mathrm{B}},\alpha_{\mathrm{A}},\alpha_{\mathrm{E}})=(0.1,0.2,0.7)$:
\begin{equation}
    R_i = 100 \sum_{\tau\in\{\mathrm{B},\mathrm{A},\mathrm{E}\}} \frac{\alpha_\tau}{|\mathcal{K}_i^\tau|} \sum_{k_{ij}\in\mathcal{K}_i^\tau} \tilde{z}_{ij},
    \label{eq:rubric_score}
\end{equation}
keeping each tier's score budget invariant to item count while emphasizing fine-grained expert execution.

\begin{table*}[!t]
\centering
\small
\setlength{\tabcolsep}{2.4pt}
\renewcommand{\arraystretch}{1.16}
\providecommand{\mainmodellogo}[1]{\raisebox{-0.25ex}{\includegraphics[width=1.8ex,height=1.8ex,keepaspectratio]{figures/logos/logo_#1.pdf}}\hspace{0.4em}}
\begin{tabular*}{\textwidth}{@{\extracolsep{\fill}}l ccc ccc ccc@{}}
\toprule
& \multicolumn{3}{c}{\textbf{Benchmark Scores}} & \multicolumn{3}{c}{\textbf{Diagnostic Clusters (\%)}} & \multicolumn{3}{c}{\textbf{Rollout Statistics}} \\
\cmidrule(lr){2-4}\cmidrule(lr){5-7}\cmidrule(lr){8-10}
\rowcolor{tableheader}
\textbf{Model} & \mbox{\textbf{Overall}\,$S\,{\uparrow}$} & \mbox{\textbf{General}\,$D\,{\uparrow}$} & \mbox{\textbf{Rubrics}\,$R\,{\uparrow}$} & \mbox{\textbf{Kinematic}\,${\uparrow}$} & \mbox{\textbf{Causal}\,${\uparrow}$} & \mbox{\textbf{Presentation}\,${\uparrow}$} & \textbf{Turns} & \textbf{Tokens} & \textbf{Calls} \\
\midrule
\rowcolor{tablerow}
\mainmodellogo{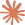}Claude Opus 5.5   & \textbf{70.09} & \textbf{74.01} & \textbf{66.17} & \textbf{69.81} & \textbf{65.44} & \textbf{69.85} & 173.9 & 60.1\,M & 194.7 \\
\mainmodellogo{claude}Claude Sonnet 5.5 & \underline{68.64} & 72.94 & \underline{64.34} & \underline{64.15} & \underline{63.19} & \underline{68.04} & 225.9 & 84.6\,M & 260.1 \\
\rowcolor{tablerow}
\mainmodellogo{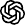}GPT-6 Astra       & 66.88 & \underline{73.64} & 60.11 & 63.68 & 59.92 & 63.66 & 75.9 & 10.6\,M & 78.7 \\
\mainmodellogo{openai}GPT-6.1 Sol       & 64.97 & 72.12 & 57.82 & 59.43 & 56.65 & 60.31 & 91.9 & 13.2\,M & 99.2 \\
\rowcolor{tablerow}
\mainmodellogo{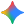}Gemini 4 Argon    & 60.42 & 68.05 & 52.80 & 44.34 & 56.24 & 64.43 & 57.1 & 10.4\,M & 103.1 \\
\mainmodellogo{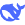}DeepSeek-V4.1-Flash  & 59.90 & 70.36 & 49.45 & 44.81 & 50.72 & 54.38 & 197.3 & 63.6\,M & 228.8 \\
\rowcolor{tablerow}
\mainmodellogo{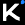}Kimi K3.1 Pro       & 59.67 & 70.21 & 49.12 & 57.08 & 51.94 & 55.67 & 93.1 & 17.2\,M & 165.8 \\
\mainmodellogo{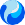}HY4              & 55.54 & 67.43 & 43.65 & 36.32 & 40.08 & 55.93 & 124.3 & 18.5\,M & 131.8 \\
\rowcolor{tablerow}
\mainmodellogo{openai}GPT-5.6 Sol       & 53.80 & 66.61 & 41.00 & 38.21 & 43.35 & 46.39 & 83.7 & 12.9\,M & 109.9 \\
\mainmodellogo{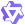}Qwen3.8 Max         & 50.96 & 61.91 & 40.01 & 33.96 & 36.20 & 50.26 & 133.1 & 30.1\,M & 159.3 \\
\rowcolor{tablerow}
\mainmodellogo{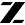}GLM-5.3 Flash        & 42.13 & 55.80 & 28.45 & 18.87 & 28.43 & 39.43 & 267.1 & 58.9\,M & 296.2 \\
\bottomrule
\end{tabular*}
\caption{\textbf{Main results on the \benchmarktaskcount{}-task FrontierAnimation benchmark.} Across all $1{,}265$ deliverables ($40$ 2D and $75$ 3D tasks per model), we report task-averaged means for \textbf{Overall} ($S$), anchored \textbf{General} quality ($D$), and prerequisite-gated \textbf{Rubrics} fulfillment ($R$), item-level rubric pass rates (\%) for the three diagnostic capability clusters (\textbf{Kinematic}: \emph{Structural Kinematics}, $212$ criteria; \textbf{Causal}: \emph{Causal Interaction}, $489$; \textbf{Presentation}: \emph{Scene Presentation}, $388$), and cleaned per-task rollout means (agent \textbf{Turns}, cumulative reported \textbf{Tokens} in millions, and tool \textbf{Calls}). \textbf{Bold} and \underline{underlined} entries mark the best and second-best values in each evaluation column.}
\label{tab:main_results}
\end{table*}

\subsection{General Quality and Score Aggregation}
\label{sec:eval_general}

\noindent\textbf{Anchored general quality.}
Whereas $R_i$ verifies task-specific requirements, $D_i$ evaluates visual craft over $\mathcal{E}_i^{\mathrm{vis}}$ across seven dimensions: \emph{visual rendering and form completion}, \emph{visual design and composition}, \emph{subject and scene consistency}, \emph{motion quality and smoothness}, \emph{temporal and content coherence}, \emph{camera and viewpoint presentation}, and \emph{pacing and closure}.
Because standard VLM scales often mistake error-free simplicity for high quality, our visual judge scores each dimension via $\min(a_{i,u}, c_{i,u})\in\{1,\dots,5\}$, decoupling an accomplishment anchor $a_{i,u}$ from a defect-severity ceiling $c_{i,u}$.
Rather than deducting from a default score, $a_{i,u}$ must be earned through progressive relational precision within the chosen aesthetic rather than photorealism or asset complexity, while $c_{i,u}$ caps the rating by the worst confirmed or recurrent defect, backed by timestamped frame citations and consistency checks.

\noindent\textbf{Score aggregation and diagnosis.}
Rescaling the seven dimension ratings into $D_i$ yields the task overall score $S_i$:
\begin{equation}
    D_i = \frac{100}{35} \sum_{u=1}^{7} \min(a_{i,u},\, c_{i,u}), \quad S_i = \tfrac{1}{2}(D_i + R_i).
    \label{eq:general_and_composite}
\end{equation}
Model-level benchmark scores average valid task scores equally across all scored tasks without imputing missing outputs, while pooling effective verdicts $\tilde{z}_{ij}$ by $\gamma_i(k_{ij})$ in Eq.~\eqref{eq:diagnostic_coverage} yields unweighted item-level pass rates across all nine diagnostic categories and three capability clusters.
\blue{We assess agreement with human preferences in Table~\ref{tab:human_alignment}.}
\section{Experiments}
\label{sec:experiments}

\subsection{Experimental Setup}
\label{sec:exp_setup}

We evaluate eleven frontier coding agents across all \benchmarktaskcount{} tasks ($1{,}265$ complete deliverables): Claude Opus~5.5~\cite{anthropic2026opus55}, Claude Sonnet~5.5~\cite{anthropic2026sonnet55}, GPT-6 Astra~\cite{openai2026gpt6astra}, GPT-6.1 Sol~\cite{openai2026gpt61sol}, Gemini~4 Argon~\cite{google2026gemini4argon}, DeepSeek-V4.1-Flash~\cite{xu2026deepseek}, Kimi~K3.1 Pro~\cite{moonshot2026kimik31pro}, HY4~\cite{tencent2026hy4}, GPT-5.6 Sol~\cite{openai2026gpt56sol}, Qwen3.8 Max~\cite{qwen38}, and GLM-5.3 Flash~\cite{zai2026glm53}.
Each model runs in an isolated workspace via its official coding harness over a frozen 2D/3D rendering toolchain with high or maximum reasoning effort, $\sim\!1\text{M}$-token context, and up to $2{,}000$ tool calls per task.
We use Qwen3.8-Flash~\cite{qiu2026design} as the primary multimodal judge and report task-averaged means across all \benchmarktaskcount{} tasks for $S$, $D$, $R$, and rollout usage, alongside item-level pass rates across the three diagnostic clusters.

\subsection{Main Results}
\label{sec:main_results}

Table~\ref{tab:main_results} reports benchmark scores, cluster pass rates, and rollout usage across eleven models, yielding four findings:

\noindent\textbf{Programmatic animation remains far from saturated.}
Overall scores range from $42.13$ to $70.09$ across the eleven models (mean $59.36$), led by Claude Opus~5.5 ($70.09$), Claude Sonnet~5.5 ($68.64$), and GPT-6 Astra ($66.88$).
Even with iterative visual inspection and large tool budgets, the strongest coding agents remain nearly $30$ points below ceiling and drop consistently from 2D to 3D, confirming the difficulty of multi-stage spatiotemporal control.

\noindent\textbf{Visual craft outpaces relational fulfillment.}
Every model scores higher on general quality $D$ (from $55.80$ to $74.01$, mean $68.46$) than on rubric fulfillment $R$ (from $28.45$ to $66.17$, mean $50.27$), leaving an $18.20$-point mean gap.
Across the top seven models, $D$ varies by under six points whereas $R$ spreads over $17$ points; for example, DeepSeek-V4.1-Flash beats Gemini~4 Argon on $D$ ($70.36$ vs.\ $68.05$) yet trails on $R$ ($49.45$ vs.\ $52.80$), showing that visually clean frames often mask broken causal and temporal logic.

\noindent\textbf{Kinematic and causal bottlenecks dominate.}
Mean pass rates across models drop from $57.12\%$ on Scene Presentation to $50.20\%$ on Causal Interaction and $48.24\%$ on Structural Kinematics, showing that articulation, physics, and contact remain harder than audiovisual staging and visual layout.
Claude Opus~5.5 and Sonnet~5.5 lead all three clusters, while models with similar overall scores can differ substantially across clusters.
Gemini~4 Argon outperforms Kimi~K3.1 Pro on Scene Presentation ($64.43\%$ vs.\ $55.67\%$), but trails on Structural Kinematics ($44.34\%$ vs.\ $57.08\%$).

\begin{figure}[t]
    \centering
    \includegraphics[width=\columnwidth]{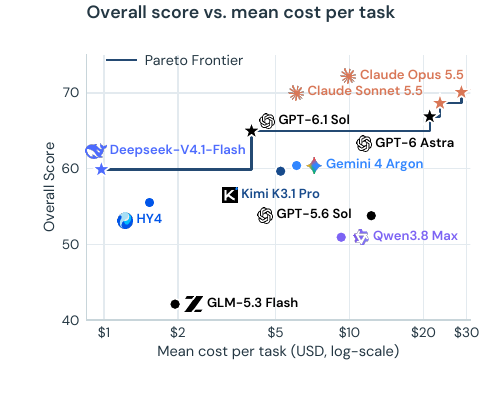}
    \caption{\textbf{Overall score versus mean API cost per task.} Each point represents one agent. Costs use pricing-range midpoints on a log scale; the solid line marks the Pareto frontier.}
    \label{fig:score-cost-frontier}
\end{figure}

\noindent\textbf{Token and cost budgets decouple from quality.}
Mean rollouts range from $10.4\text{M}$ to $84.6\text{M}$ tokens and from $57.1$ to $267.1$ turns without monotonic gains: Claude Opus~5.5 ($60.1\text{M}$ tokens, $173.9$ turns) and Sonnet~5.5 ($84.6\text{M}$ tokens, $225.9$ turns) pair deep iteration with the highest scores, whereas GPT-6 Astra, GPT-6.1 Sol, and Gemini~4 Argon reach the top five within $13.2\text{M}$ tokens and $91.9$ turns, and GLM-5.3 Flash ($58.9\text{M}$, $267.1$ turns) expends heavy repair budgets for the lowest score.
Accounting for model pricing further reshapes efficiency, as mean API cost per task spans from $\$0.98$ to $\$28.54$ (Figure~\ref{fig:score-cost-frontier}): low unit rates place DeepSeek-V4.1-Flash ($\$0.98$, despite $63.6\text{M}$ tokens) and GPT-6.1 Sol ($\$3.99$) on the low- and mid-cost steps of the Pareto frontier ahead of GPT-6 Astra ($\$21.19$), Claude Sonnet~5.5 ($\$23.34$), and Claude Opus~5.5 ($\$28.54$), while costlier runs such as GPT-5.6 Sol ($\$12.26$) and Qwen3.8 Max ($\$9.25$) fall well below the cost-quality frontier.

\subsection{Further Analysis}
\label{sec:further_analysis}

\begin{figure*}[t]
    \centering
    \includegraphics[width=\textwidth]{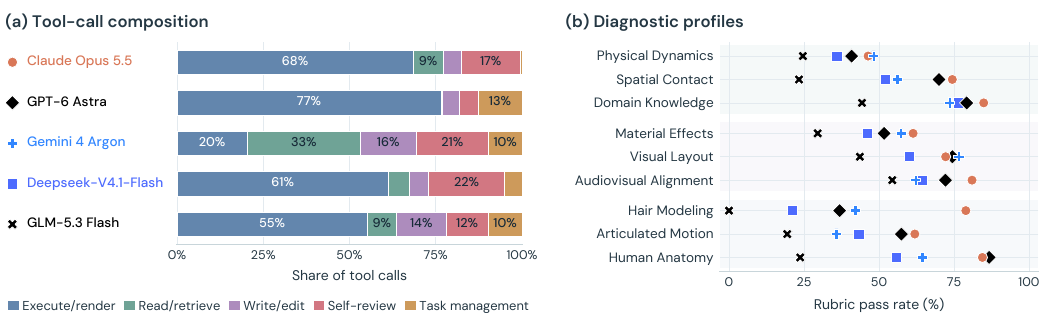}
    \caption{\blue{\textbf{Tool-call composition and diagnostic profiles.} (a) Tool-call shares pooled over tasks within each model and normalized to $100\%$, with categories listed below the panel. Generic execution interfaces may also contain reads, edits, and checks. (b) Pooled rubric pass rates (Qwen3.8-Flash). Colors and shapes identify the same five models across 2D and 3D tasks. All points remain on their category row; only marker overlaps above $30\%$ receive small horizontal offsets to keep overlapping model markers distinguishable.}}
    \label{fig:analysis-profiles}
\end{figure*}

\subsubsection{Effectiveness and Limits of Self-Review}
\label{sec:tool_use_self_correction}

\begin{figure*}[t]
    \centering
    \includegraphics[width=\textwidth]{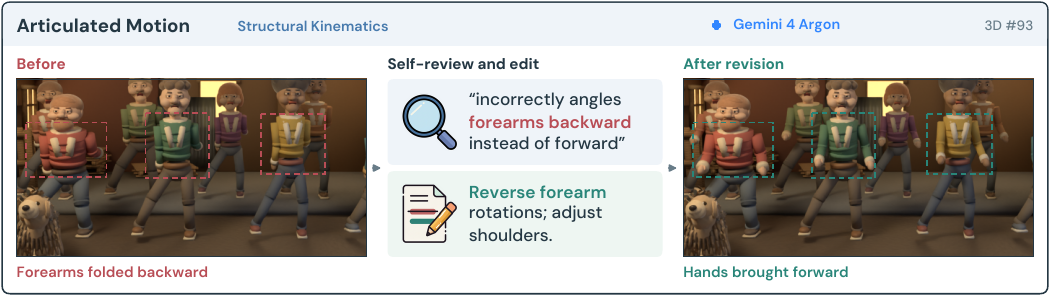}
    \caption{\blue{\textbf{Pose correction following self-review.} Matched before/after frames bracket Gemini~4 Argon's diagnosis and joint-rotation edit. Dashed boxes highlight the forearm-orientation changes for the three foreground dancers. The final submission's rubric evaluation identifies unresolved whole-body coordination, including missing arm-step coupling and shoulder-hip counter-rotation.}}
    \label{fig:self-review-cases}
    \label{fig:self-inspection-example}
\end{figure*}

\blue{\noindent While tool-call composition varies widely (Figure~\ref{fig:analysis-profiles}(a)), self-review frequency alone does not explain final quality across models.
GPT-6 Astra and GPT-6.1 Sol achieve high overall scores with relatively few calls and tokens (Table~\ref{tab:main_results}), with Astra averaging just $4.4$ detected review calls per task versus $50.3$ for the lower-scoring DeepSeek-V4.1-Flash.
Meanwhile, Gemini~4 Argon allocates about $21\%$ of calls to self-review, leading non-GPT/Claude models in overall score with generally stronger diagnostic results than DeepSeek-V4.1-Flash and GLM-5.3 Flash (Figure~\ref{fig:analysis-profiles}(b)).
As Figure~\ref{fig:self-review-cases} shows, such checks can yield concrete improvements: Gemini diagnoses backward forearm angles and adjusts shoulder and elbow rotations to bring the foreground dancers' hands forward.
Even so, the final evaluation still flags missing arm-step coupling and shoulder-hip counter-rotation, showing that fixing a local pose does not ensure coordinated motion across body parts over time.
GLM-5.3 Flash exposes an even broader repair bottleneck: despite devoting roughly $12\%$ of calls to self-review, it posts the lowest overall score and weak results across the nine diagnostic categories.
Qualitative trajectory inspection suggests that flawed initial implementations create numerous defects, while limited editing ability leaves detected issues unresolved as the budget runs out.
Effective self-review therefore depends on both accurate diagnosis and the capacity to implement and verify corrections over time.}

\subsubsection{Fine-Grained Capability Analysis}
\label{sec:fine_grained_capabilities}

\begin{table}[!htbp]
    \color{black}
    \centering
    \caption{\textbf{Fine-grained performance.} Eleven-model means.}
    \label{tab:fine_grained_factors}
    \small
    \setlength{\tabcolsep}{2pt}
    \renewcommand{\arraystretch}{1.15}
    \begin{tabular}{>{\raggedright\arraybackslash}p{\dimexpr.45\linewidth-2\tabcolsep\relax}>{\centering\arraybackslash}p{\dimexpr.16\linewidth-2\tabcolsep\relax}>{\centering\arraybackslash}p{\dimexpr.16\linewidth-2\tabcolsep\relax}>{\centering\arraybackslash}p{\dimexpr.23\linewidth-2\tabcolsep\relax}}
    \toprule[0.8pt]
    \textbf{Group} & \textbf{Rubrics} & \textbf{General} & \textbf{Overall} \\
    \midrule
    \rowcolor{tableheader}
    \multicolumn{4}{l}{\textbf{(a) Final video duration}} \\
    $\leq$30 s & 43.01 & 64.10 & 53.56 \\
    31-60 s & 43.60 & 68.26 & 55.93 \\
    61-120 s & 54.07 & 68.20 & 61.13 \\
    $>$120 s & 62.27 & 73.51 & 67.89 \\
    \midrule
    \rowcolor{tableheader}
    \multicolumn{4}{l}{\textbf{(b) Query specificity}} \\
    Detailed specifications & 43.71 & 66.32 & 55.02 \\
    Key constraints & 48.20 & 68.50 & 58.35 \\
    High-level goals & 64.06 & 71.93 & 68.00 \\
    \midrule
    \rowcolor{tableheader}
    \multicolumn{4}{l}{\textbf{(c) Rendering stack}} \\
    Blender & 41.66 & 63.99 & 52.83 \\
    Three.js & 50.81 & 70.50 & 60.65 \\
    Remotion & 53.35 & 76.05 & 64.70 \\
    HyperFrames & 60.99 & 73.46 & 67.23 \\
    \bottomrule[0.8pt]
    \end{tabular}
\end{table}
\begin{table}[!htbp]
    \color{black}
    \centering
    \caption{\textbf{Agreement with human preferences.}}
    \label{tab:human_alignment}
    \small
    \setlength{\tabcolsep}{2pt}
    \renewcommand{\arraystretch}{1.15}
    \begin{tabular}{>{\raggedright\arraybackslash}p{\dimexpr.45\linewidth-2\tabcolsep\relax}>{\centering\arraybackslash}p{\dimexpr.16\linewidth-2\tabcolsep\relax}>{\centering\arraybackslash}p{\dimexpr.16\linewidth-2\tabcolsep\relax}>{\centering\arraybackslash}p{\dimexpr.23\linewidth-2\tabcolsep\relax}}
    \toprule[0.8pt]
    \textbf{Domain / Metric} & \textbf{Rubrics} & \textbf{General} & \textbf{Overall} \\
    \midrule
    \rowcolor{tableheader}
    \multicolumn{4}{l}{\textbf{(a) Human-judge preference agreement (\%)}} \\
    Applied Sciences & 83.04 & 86.16 & 83.48 \\
    Virtual Scenes & 82.26 & 86.56 & 83.33 \\
    Audiovisual Arts & 79.44 & 87.85 & 79.44 \\
    Cultural Narratives & 88.50 & 89.38 & 89.38 \\
    Formal Reasoning & 82.35 & 79.41 & 82.35 \\
    \rowcolor{tablerow}
    \textbf{All domains} & \textbf{83.09} & \textbf{86.39} & \textbf{83.67} \\
    \midrule
    \rowcolor{tableheader}
    \multicolumn{4}{l}{\textbf{(b) Model-level rank correlation}} \\
    Spearman $\rho$ & \textbf{1.000} & 0.991 & \textbf{1.000} \\
    \bottomrule[0.8pt]
    \end{tabular}
    \end{table}

\blue{\noindent Low category means can reflect either a shared bottleneck or a wide capability gap across models.
Physical Dynamics exemplifies the former, with a $37.7\%$ mean pass rate and even the best model reaching only $50.2\%$ (Figure~\ref{fig:overview}(c)).
By contrast, Hair Modeling has an even lower mean ($33.0\%$) yet shows a sharp divide: Claude Opus~5.5 reaches $78.9\%$, whereas GLM-5.3 Flash passes none of the $19$ criteria across ten tasks (Figure~\ref{fig:analysis-profiles}(b)).
Substantial spreads in Spatial Contact and Human Anatomy likewise highlight differences in structural modeling capabilities.
Across instruction-specificity groups (Table~\ref{tab:fine_grained_factors}), rubric fulfillment also varies far more than general quality: detailed-specification tasks score $43.71$ on Rubrics versus $64.06$ for high-level goals (a $20.35$-point gap), whereas General differs by only $5.61$ points.
This contrast suggests that meeting precise requirements poses a stronger bottleneck than general presentation in the detailed group.
Still, because these groups also vary in task content, rendering stack, and 2D/3D composition, the comparison does not isolate the effect of instruction wording.
Likewise, while longer final videos score higher, duration is itself an execution outcome, so this association does not establish that longer tasks are easier.}

\subsubsection{Alignment with Human Preferences}
\label{sec:human_alignment}

\noindent To reduce ambiguity from near-tied scores, we retain only within-task comparisons where both human annotators agree and the absolute score margins for Rubrics, General, and Overall each exceed a minimum separation threshold.
We evaluate human-judge preference agreement on the resulting $698$ pairwise comparisons across $103$ tasks (Table~\ref{tab:human_alignment}(a)).
Across these filtered comparisons, Rubrics, General, and Overall achieve agreement rates of $83.09\%$, $86.39\%$, and $83.67\%$, respectively.
Preference agreement remains consistent under equal task weighting and exhibits no significant variation across the three scoring metrics, between the 2D and 3D tracks, or across the five macro-domains, while rising steadily as score separation widens to reflect clearer human preferences at larger margins.
At the model level, a human Bradley-Terry ranking fitted to pairwise judgments across all eleven evaluated agents exactly matches our benchmark rankings for both Rubrics and Overall (Spearman $\rho=1.000$; Table~\ref{tab:human_alignment}(b)), whereas General differs by only one adjacent model swap ($54$ of $55$ pairwise orderings, $\rho=0.991$).
Together, these results demonstrate that our evaluation protocol yields reliable aggregate model ordering even alongside occasional instance-level disagreement on individual comparisons.
\section{Conclusion}
\label{sec:conclusion}

We introduced \textbf{FrontierAnimation}, a benchmark of \benchmarktaskcount{} grounded 2D and 3D tasks across fourteen domains and four stacks for diagnosing coding agents in open-ended animation.
Pairing multimodal conditioning with DAG-gated rubrics ($1{,}437$ criteria across nine categories) and anchored grading over visual, audio, and project-state evidence reproduces the human ranking of all eleven agents.
Across $1{,}265$ deliverables, the top agent scores $70.1$, while an $18.2$-point mean gap between general quality and rubrics shows that visual polish routinely masks broken relational logic, from shared bottlenecks in Physical Dynamics ($50.2\%$ best) to wide divides in hair, contact, and anatomy.
Trajectory analyses show that token spend and self-review cannot ensure faithful motion when local fixes miss whole-body coordination, motivating physics-aware planning, cross-modal constraint verification, and multi-turn code repair.
\section*{LLM Usage Statement}

During benchmark construction (Section~\ref{sec:method}), large language models assisted in drafting task queries and checking and refining task specifications and rubrics, with human review.
The coding agents listed in Section~\ref{sec:exp_setup} generated the evaluated animation programs and deliverables, and Qwen3.8-Flash served as the primary multimodal judge for rubric fulfillment and general quality; the resulting scores were aggregated under the evaluation protocol to obtain benchmark model rankings.
After the manuscript was drafted, LLMs assisted with language polishing, organization, and reference checking.
The authors remain responsible for the benchmark design, evaluation, reported results, and the accuracy and integrity of the final manuscript.

{
    \small
    \bibliographystyle{ieeenat_fullname}
    \bibliography{main}
}

\clearpage
\appendix
\setcounter{page}{1}
\renewcommand{\thepage}{S\arabic{page}}
\setcounter{figure}{0}
\setcounter{table}{0}
\setcounter{equation}{0}
\renewcommand{\thefigure}{S\arabic{figure}}
\renewcommand{\thetable}{S\arabic{table}}
\renewcommand{\theequation}{S\arabic{equation}}
\renewcommand{\theHfigure}{supp.\arabic{figure}}
\renewcommand{\theHtable}{supp.\arabic{table}}
\renewcommand{\theHequation}{supp.\arabic{equation}}
\maketitlesupplementary

\setcounter{topnumber}{4}
\setcounter{dbltopnumber}{4}
\setcounter{totalnumber}{6}
\renewcommand{\topfraction}{0.92}
\renewcommand{\dbltopfraction}{0.92}
\renewcommand{\textfraction}{0.06}
\renewcommand{\floatpagefraction}{0.75}
\renewcommand{\dblfloatpagefraction}{0.75}
\raggedbottom
\makeatletter
\setlength{\@fptop}{0pt}
\setlength{\@dblfptop}{0pt}
\setlength{\@fpsep}{12pt}
\setlength{\@dblfpsep}{16pt}
\makeatother

\suppressfloats[t]
\noindent This supplement details benchmark construction (Section~\ref{sup:construction}), evaluation and execution (Sections~\ref{sup:evaluation}--\ref{sup:setup}), human validation (Section~\ref{sup:human}), additional quantitative results (Section~\ref{sup:results}), and qualitative case studies (Section~\ref{sup:cases}).

\section{Benchmark Composition and Construction}
\label{sup:construction}

\subsection{Task and rubric inventory}
FrontierAnimation contains \benchmarktaskcount{} tasks: 40 require 2D animation and 75 require 3D animation. Both cover all fourteen application domains, grouped into the same five broader domains (Table~\ref{tab:sup_domains}). The frozen rubric contains 1,437 binary rules: 517 for 2D and 920 for 3D, comprising 374 Basic, 566 Advanced, and 497 Expert rules. An additional 121 prerequisite-only nodes support dependency propagation without contributing points directly. Of the scored rules, 1,089 are assigned to a single diagnostic category; the remaining 348 contribute to Rubrics but are excluded from category profiles (Table~\ref{tab:sup_inventory}).
\begin{table}[tp]
\centering
\caption{\textbf{Domain coverage.} Task counts for the 2D and 3D components and the number of scored criteria. Each component covers the full set of fourteen application domains.}
\label{tab:sup_domains}
\small
\setlength{\tabcolsep}{3.3pt}
\renewcommand{\arraystretch}{1.12}
\begin{tabular}{lrrr}
\toprule
Subdomain & 2D & 3D & Rules\\
\midrule
\rowcolor{tableheader}\multicolumn{4}{l}{\textbf{Applied Sciences}} \\
Scientific Mechanisms & 3 & 6 & 82 \\
Manufacturing Processes & 3 & 6 & 110 \\
Animal Ecology & 2 & 5 & 83 \\
Mechanical Systems & 2 & 6 & 109 \\
\rowcolor{tableheader}\multicolumn{4}{l}{\textbf{Virtual Scenes}} \\
Architectural Environments & 3 & 7 & 181 \\
Product Showcases & 4 & 5 & 127 \\
Gameplay Scenes & 3 & 6 & 100 \\
\rowcolor{tableheader}\multicolumn{4}{l}{\textbf{Audiovisual Arts}} \\
Motion Graphics & 4 & 6 & 136 \\
Visual Effects & 3 & 3 & 72 \\
Musical Performance & 3 & 2 & 65 \\
\rowcolor{tableheader}\multicolumn{4}{l}{\textbf{Cultural Narratives}} \\
Cultural Heritage & 3 & 6 & 130 \\
Character Narratives & 2 & 6 & 135 \\
\rowcolor{tableheader}\multicolumn{4}{l}{\textbf{Formal Reasoning}} \\
Data Visualization & 3 & 6 & 61 \\
Reasoning Puzzles & 2 & 5 & 46 \\
\midrule
\textbf{Total} & 40 & 75 & 1,437 \\
\bottomrule
\end{tabular}
\end{table}
\begin{table}[tp]
\centering
\caption{\textbf{Diagnostic coverage.} Each scored criterion has at most one diagnostic label; tasks may contribute to multiple categories. Unclassified criteria still contribute to Rubrics.}
\label{tab:sup_inventory}
\small
\setlength{\tabcolsep}{3.3pt}
\renewcommand{\arraystretch}{1.12}
\begin{tabular}{lrr}
\toprule
Category & Tasks & Rules\\
\midrule
Human Anatomy (HA) & 32 & 59 \\
Hair Modeling (HM) & 10 & 19 \\
Articulated Motion (AM) & 58 & 134 \\
Physical Dynamics (PD) & 79 & 203 \\
Spatial Contact (SC) & 86 & 180 \\
Domain Knowledge (DK) & 47 & 106 \\
Audiovisual Alignment (AA) & 43 & 79 \\
Material Effects (ME) & 69 & 176 \\
Visual Layout (VL) & 70 & 133 \\
\midrule
Unclassified scored rules & --- & 348 \\
All scored rules & 115 & 1437 \\
Prerequisite-only rules & --- & 121 \\
\bottomrule
\end{tabular}
\end{table}

Every task includes an instruction. Primary input labels are text (96), image (10), video (5), audio (2), and file (2); these single labels do not enumerate all attached modalities. Sources consulted during construction are distinct from references supplied to the generation agent.

\subsection{Grounded requirements and creative freedom}
Construction starts from anticipated capability gaps and meaningful events or factual relations; candidate tasks and pilot outputs then guide refinement of the taxonomy and task selection. Event grounding specifies a complete dynamic relation. For example, Nexus Graph requires traffic to return to a previously served downstream node through a route that avoids the failed component; a recovery label alone is insufficient. Fact grounding preserves the meaning, units, scope, and qualifications of source claims (Table~\ref{tab:sup_grounding}).

\begin{table*}[tp]
\centering
\caption{\textbf{Fact-grounded task examples.} Requirements are condensed from the frozen instructions to illustrate benchmark design. The input column lists materials supplied to the agent, separately from sources consulted during construction.}
\label{tab:sup_grounding}
\small\setlength{\tabcolsep}{5pt}\renewcommand{\arraystretch}{1.16}
\begin{tabular}{>{\raggedright\arraybackslash}p{.15\textwidth}>{\raggedright\arraybackslash}p{.25\textwidth}>{\raggedright\arraybackslash}p{.31\textwidth}>{\raggedright\arraybackslash}p{.21\textwidth}}
\toprule
Task and agent input & Grounded fact & Required observable relation & Creative freedom and constraints \\
\midrule
Pitcher--bat mutualism (3D, task 238); textual instruction & The instruction reports an estimated mean contribution of 33.8\% to foliar nitrogen from bat feces, with an approximately 11--56\% confidence interval and $n=38$. & Show shelter above the fluid, droppings entering the pitcher, and nutrients reaching the plant. Distinguish echo detection from roost choice and identify the study scope. & Stylized cutaways, waves, and nutrient graphics are allowed. The bat must not appear to be digested, and the estimate must retain its scope as a contribution to foliar nitrogen. \\
\addlinespace
Electricity visualization (3D, task 262); observation CSV and data dictionary & The supplied indicator is annual electricity consumption in kWh per person. The instruction specifies trajectories for 2000--2023 and four country endpoints. & Preserve country identity through network-to-line and endpoint-to-bar transitions; use shared comparison scales; retain missing observations as gaps; derive geometry from unrounded values. & The network and sector examples may be designed freely. Without sector-share data, flow widths cannot represent invented percentages or imply an exhaustive classification. \\
\bottomrule
\end{tabular}
\end{table*}

\noindent\textbf{Instruction specificity.}
\emph{Detailed specifications}, \emph{Key constraints}, and \emph{High-level goals} describe the creative decisions left open by an instruction, separately from execution difficulty. These are groups within the task set, rather than three versions of each task. For the exploratory main-text grouping, appearance, staging, and presentation are each rated 0--3, from unspecified to densely prescribed. Sums of 8--9, 6--7, and 0--5 yield 46, 41, and 28 tasks, respectively. The corpus-relative thresholds preserve tied sums and were chosen without model scores. The model-generated annotations lack independent validation, and the groups differ in content and in the proportion of 2D tasks. Nexus Graph prescribes six stages, exact text, and a palette; the derivative task leaves pacing, transitions, and visual style open.

\subsection{Task selection and rule filtering}
\noindent\textbf{Task selection.}
Task selection balances coverage across application domains with weighted pilot Rubrics performance across models. For 2D, quotas start at two tasks per domain and increase to the target size. Within each domain, higher aggregate scores receive greater removal priority, with lower between-model dispersion breaking ties. The task set is fixed before individual rules are filtered.

\noindent\textbf{Rule filtering.}
Rules are screened independently (Table~\ref{tab:sup_filter}). Of 860 candidate rules for the selected 2D tasks, 366 met the saturation condition; tier protection retained 23 of these, leaving 517 rules after 343 removals. Removed ancestors needed by retained rules remain as prerequisite-only nodes. The final 3D set contains 920 scored rules. Pilot artifacts and judgments are reused where applicable; evaluation on the frozen set does not alter task or rule selection.

Task scores summarize complete sets of requirements, whereas rule pass rates describe individual requirements. A widely satisfied rule can therefore be removed from a retained task without discarding its remaining challenges. Domain coverage constrains task selection; tier coverage and prerequisites constrain rule removal.

\begin{table}[tbp]
\centering
\caption{\textbf{Rule filtering during construction.} Candidate rules remain subject to tier and dependency protection. Task removal separately considers task-level performance and domain coverage.}
\label{tab:sup_filter}
\small\setlength{\tabcolsep}{4pt}\renewcommand{\arraystretch}{1.12}
\begin{tabular}{l>{\raggedright\arraybackslash}p{.34\columnwidth}>{\raggedright\arraybackslash}p{.44\columnwidth}}
\toprule
 & Removal candidate & Protection and treatment \\
\midrule
2D & At least 9 models judged, all with effective pass verdicts. & Retain at least two scored rules per tier; preserve required removed ancestors as prerequisite-only nodes. \\
3D & At least 8 models have effective pass verdicts; others may fail or remain pending. & Retain at least two scored rules per tier; keep required prerequisites in the scored set. \\
\bottomrule
\end{tabular}
\end{table}

\newpage
\noindent\textbf{Permitted simplifications.}
Each scored rule records pass and fail conditions, permitted simplifications, requested evidence, tier, and prerequisites. The Nexus Graph console rule allows keyframed dragging without a cursor or live terminal but requires the slider transition, status-text change, and grid-ripple feedback, distinguishing observable requirements from the methods used to implement them.

For a 3D example, the polar bear's lying-down rule accepts keyframed, procedural, or baked motion without requiring internal mass parameters. It still requires coordinated limb flexion, torso descent, and visible transfer of support to the abdomen. These permissions apply to the specified criterion; they do not grant a general exemption from other contact or motion requirements.
\twocolumn[{%
\begin{minipage}{\textwidth}
\section{Evaluation Details and Worked Examples}
\label{sup:evaluation}
\subsection{Evidence construction}
The evidence catalog pairs the delivered video with indexed samples (Figure~\ref{fig:sup_evidence}; Table~\ref{tab:sup_evidence}). Frames retain source identities and exact presentation timestamps. Reference inputs and agent self-inspection images remain separate from final-output evidence. Unreadable required evidence leaves evaluation incomplete; it does not imply a quality score of zero.\par
{
\captionsetup{hypcap=false}
\centering
\includegraphics[width=.93\textwidth]{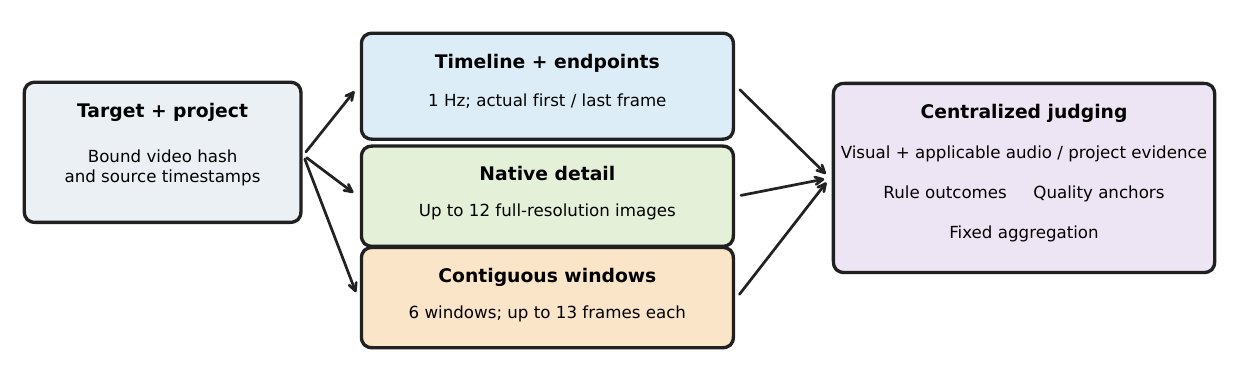}
\captionof{figure}{\textbf{Evidence at complementary scales.} Timeline samples locate stages, native-resolution images resolve spatial detail, and contiguous windows reveal local motion. Sampling can miss events between windows; audio and engineering require separate evidence.}
\label{fig:sup_evidence}
}

{
\captionsetup{hypcap=false}
\centering
\captionof{table}{\textbf{Evidence construction and scope.} $N$ is the number of decoded video frames. Sampled frame indices are rounded to the nearest integer, with ties resolved toward the earlier source frame; duplicate frame selections are then removed.}
\label{tab:sup_evidence}
\small\setlength{\tabcolsep}{5pt}\renewcommand{\arraystretch}{1.12}
\begin{tabular}{>{\raggedright\arraybackslash}p{.15\textwidth}>{\raggedright\arraybackslash}p{.38\textwidth}>{\raggedright\arraybackslash}p{.41\textwidth}}
\toprule
Evidence & Construction & Supported observations and limits \\
\midrule
Timeline & Frames $0,30,60,\ldots$ and $N-1$. & Stage order and sampled layouts; interpolation cannot establish events in unsampled intervals. \\
Native detail & Up to 12 indices uniformly spaced over $[0,N-1]$; native-resolution RGB PNGs. & Geometry, text, surfaces, and gaps at the delivered resolution; still images cannot establish motion. \\
Local motion & Six uniformly spaced starts in $[0,N-\min(13,N)]$; up to 13 consecutive frames each. & Local paths, contact, and registration. Thirteen frames span 0.4\,s from first to last at 30\,fps. \\
Transport panels & $4\!\times\!4$ cells in a $1920\!\times\!1080$ montage; each source view is a $416\!\times\!234$ full-frame thumbnail. & Compact sample access. Thumbnail blur cannot establish a rendering defect; unused cells supply no evidence. \\
Audio & Source-linked listening observations; the reusable runner supports complete 30-second chunks. & Audible content and coarse alignment in processed audio; an unprocessed stream cannot be treated as silence. \\
Engineering & Source code, data, and project inspection, with source identity and inspection method recorded. & Non-perceptual bindings and provenance; code alone cannot establish rendered motion or audio. \\
\bottomrule
\end{tabular}\par
}

\vspace{0.4\baselineskip}
\end{minipage}%
}]

\subsection{Dependency closure and aggregation}
Let $\mathcal K_i$ denote scored rules and $\mathcal H_i$ prerequisite-only nodes for task $i$. Effective binary outcomes propagate over $\mathcal K_i\cup\mathcal H_i$ in topological order under Eq.~\eqref{eq:ancestral_gating}; only $\mathcal K_i$ enters the tier denominators. For the piano task, complete five-fingered hands are prerequisites for plausible proportions, which precede controlled articulation. Failed ancestors block dependent credit; independent rules remain eligible.

\newpage
Basic, Advanced, and Expert tiers contribute fixed budgets of 10, 20, and 70 points, respectively, divided equally among the scored rules in each tier. General averages seven anchored ratings; Overall weights General and Rubrics equally. With one accepted result per task for each model, the benchmark mean weights all 115 tasks equally:
\begin{equation}
\bar S_m=\frac{1}{115}\sum_{i=1}^{115}S_{mi}
=\frac{40}{115}\bar S_{m,\mathrm{2D}}
+\frac{75}{115}\bar S_{m,\mathrm{3D}}.
\label{eq:sup_task_mean}
\end{equation}
Missing results are not replaced by zeros.

\twocolumn[{%
\begin{minipage}{\textwidth}
\subsection{Anchored general-quality grading}
Each dimension receives the highest evidence-supported anchor, capped by the most severe demonstrated defect (Tables~\ref{tab:sup_anchors} and~\ref{tab:sup_severity}). Ratings of 2--5 require evidence of a concrete positive relationship. Temporal ratings of at least 2 require two distinct source frames, and fine rendering judgments require native-resolution detail. Minimalism, fixed cameras, and intentional stillness incur no automatic penalty. Conversely, a defect-free but elementary assembly may receive anchor 1 with severity ``none.'' General grades the quality of the presented content, while Rubrics assesses fulfillment of specified requirements. Because all seven valid ratings are at least 1, the minimum valid General score is 20 on a 100-point scale.\par
{
\captionsetup{hypcap=false}
\centering
\captionof{table}{\textbf{Positive General anchors.} Condensed English descriptions of the five rating levels. Each description is applied with dimension-specific exclusions and the defect ceilings in Table~\ref{tab:sup_severity}. The machine-readable rubric provides the full wording.}
\label{tab:sup_anchors}
\footnotesize\setlength{\tabcolsep}{4pt}\renewcommand{\arraystretch}{1.12}
\begin{tabular}{>{\raggedright\arraybackslash}p{.12\textwidth}>{\raggedright\arraybackslash}p{.15\textwidth}>{\raggedright\arraybackslash}p{.15\textwidth}>{\raggedright\arraybackslash}p{.16\textwidth}>{\raggedright\arraybackslash}p{.16\textwidth}>{\raggedright\arraybackslash}p{.16\textwidth}}
\toprule
\rowcolor{tableheader}
Dimension & 1: basic or failed & 2: local completion & 3: coordinated & 4: refined & 5: integrated precision \\
\midrule
\textbf{Rendering and form} & Recognizable assembly with elementary proportions or joints, or failed form. & Some effective contours or surfaces; key parts remain rough or inconsistent. & Coherent silhouette, volumes, major joints, and surfaces. & Controlled details, form, and surfaces persist in difficult close-ups or overlaps. & Fine contours, seams, surfaces, and marks jointly preserve local form and style across states. \\
\textbf{Design and composition} & Basic or disrupted hierarchy and grouping. & Some effective grouping or emphasis; uneven scale, spacing, or contrast. & Spacing, scale, contrast, and whitespace establish a clear hierarchy. & Controlled global layout and local spacing, even in demanding layouts. & Precise local alignment and emphasis balance layouts and guide attention. \\
\textbf{Subject and scene consistency} & Coarse identity, or broken identity or attachment relations. & Traceable identity; loose shape, attachment, or registration. & Parts, relative volumes, and appearance correspond across comparable states. & Fine identity marks, attachments, and appearance remain registered in revealing states. & Fine correspondences jointly preserve identity and spatial organization; unchanged frames alone are insufficient. \\
\textbf{Motion quality} & Elementary movement or holding, or visible execution failure. & Some effective paths, poses, phases, or holds; loose participation or handoffs. & Coordinated paths, orientation, phase, contact handoffs, or hold registration. & Refined participant control during contacts, turns, starts, stops, steps, or holds. & Adjacent frames show precise joint control of position, orientation, phase, or registration across events. \\
\textbf{Temporal and content coherence} & Separate steps or labels; dependencies remain unclear or contradictory. & Some clear states and connections; key mappings remain ambiguous. & Clear, compatible relations among states, labels, connections, and outcomes. & Precise coordination of ambiguous branches, label ownership, and state changes. & Fine attachments, persistent cues, and grouping connect local identity to overall dependencies. \\
\textbf{Camera and viewpoint} & Subject visible; important relations remain hidden or unclear. & Some visible detail; weak context, occlusion control, or orientation. & Readable detail and context; controlled occlusions and view changes. & Refined scale, separation, and orientation in difficult key views at required stages. & Precise views expose the finest relevant relations in context; fixed and orthographic views qualify. \\
\textbf{Pacing and closure} & Segments merely follow or stop; viewing opportunities are basic or disrupted. & Some effective holds or transitions; uneven timing and information load. & Coordinated viewing time, information, action stages, and actual ending. & Controlled timing of appearances, holds, transitions, and endings in dense or confusing stages. & Fine timing links understanding, action relations, and attention transfer through the actual ending. \\
\bottomrule
\end{tabular}\par
}

{
\captionsetup{hypcap=false}
\centering
\captionof{table}{\textbf{Defect ceilings.} Applied after positive-anchor selection. Severity reflects visible consequences. Repeated sampling of the same source frame, or repeated descriptions of a single observed defect, does not by itself establish recurrence.}
\label{tab:sup_severity}
\small\setlength{\tabcolsep}{4pt}\renewcommand{\arraystretch}{1.12}
\begin{tabular*}{\textwidth}{@{\extracolsep{\fill}}lc>{\raggedright\arraybackslash}p{.70\textwidth}@{}}
\toprule
Severity & Cap & Consequence \\
\midrule
None & 5 & No consequential defect is established; the positive anchor may still be 1. \\
Isolated minor & 4 & Limited local or cumulative impact without materially disrupting key relations. \\
Recurrent minor & 2 & Repeated observed defects cumulatively prevent solid coordination. \\
Major & 1 & An important subject, relation, or stage visibly fails. \\
Critical & 1 & A central viewing function or irreplaceable viewing opportunity is lost. \\
\bottomrule
\end{tabular*}\par
}

\vspace{0.4\baselineskip}
\end{minipage}%
}]

\twocolumn[{%
\begin{minipage}{\textwidth}
\subsection{A complete scoring example}
{
\captionsetup{hypcap=false}
\centering
\includegraphics[width=\textwidth]{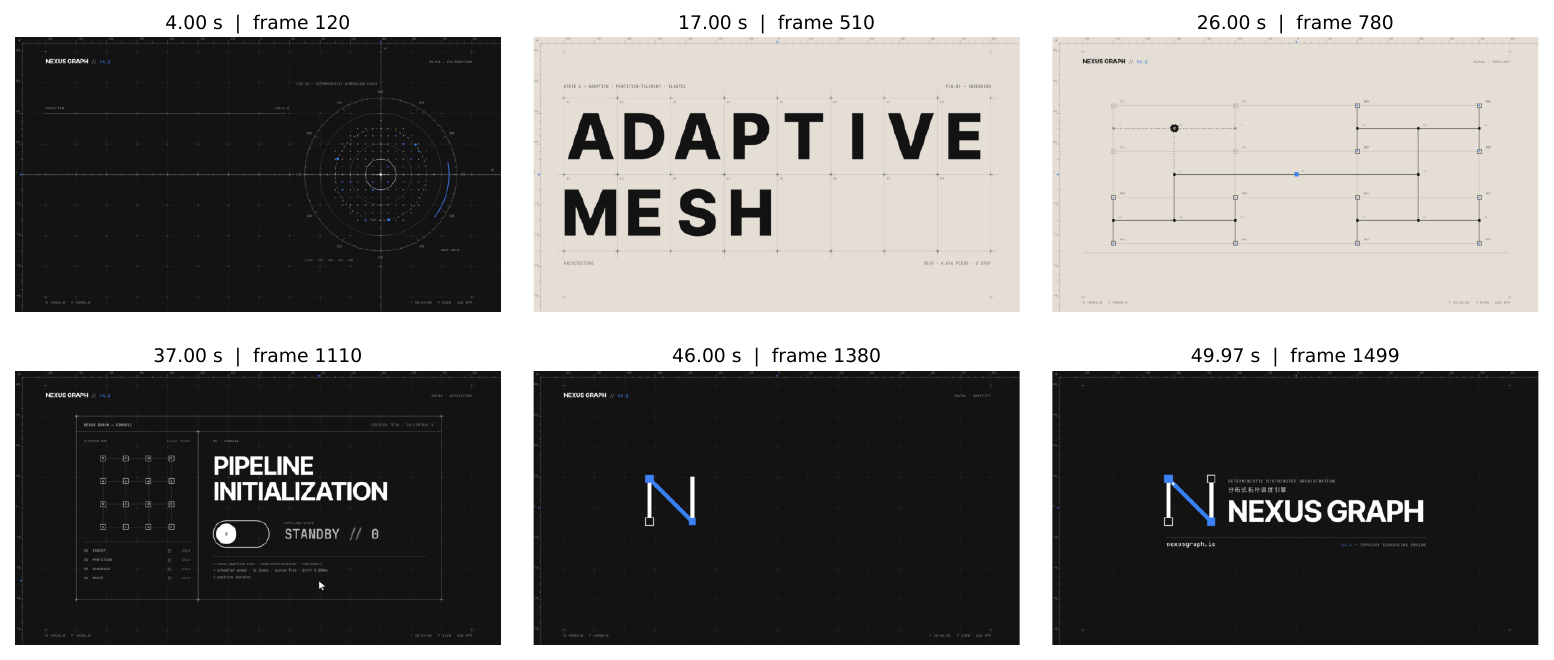}
\captionof{figure}{\textbf{Worked-example output.} Claude Opus~5.5 on Nexus Graph. Frame indices are zero-based; timestamps refer to the source video. Illustrative frames may differ from the judge's samples. Audio judgments require separate listening evidence.}
\label{fig:sup_worked_frames}
}

{
\captionsetup{hypcap=false}
\centering
\captionof{table}{\textbf{Complete rubric judgments for the Nexus Graph example (Claude Opus~5.5).} Rule suffixes identify criteria within the task. All prerequisite relations are included. Raw and effective rule outcomes coincide for this output.}
\label{tab:sup_worked}
\small
\setlength{\tabcolsep}{3.3pt}
\renewcommand{\arraystretch}{1.12}
\begin{tabular*}{\textwidth}{@{\extracolsep{\fill}}lp{.60\textwidth}lcc@{}}
\toprule
Rule & Requirement (condensed) & Parents & Raw & Effective\\
\midrule
B001 & Rulers, rings, dot convergence, and opening copy & --- & 1 & 1 \\
B007 & Tree and mesh growth with discrete particle transfer & --- & 1 & 1 \\
B009 & Bypass the failure and restore traffic to the original downstream node & --- & 1 & 1 \\
B010 & Console slider, status transition, and grid ripple & --- & 0 & 0 \\
A003 & Adjacency and path continuity during topology changes & --- & 1 & 1 \\
A005 & Activation threshold causally triggers feedback & --- & 0 & 0 \\
A006 & Geometric correspondence across stage transitions & --- & 1 & 1 \\
A007 & Background rhythm aligns with three event types & --- & 1 & 1 \\
A008 & Particle appearance remains temporally stable & --- & 1 & 1 \\
A009 & Intermediate topology growth remains traceable & --- & 1 & 1 \\
A012 & Smooth transition from the console to brand closure & --- & 0 & 0 \\
E002 & Failure response and readiness of the recovery path & B009 & 1 & 1 \\
E003 & Activation ripple propagates and dissipates & A005 & 0 & 0 \\
E004 & Brand polyline joints and final shape remain stable & --- & 1 & 1 \\
E005 & Events organize musical phrases, beyond isolated beats & A007 & 0 & 0 \\
\bottomrule
\end{tabular*}
}
\vspace{0.4\baselineskip}
\end{minipage}%
}]

Claude Opus~5.5 produces an approximately 50\,s Nexus Graph animation at $1920\!\times\!1080$ and 30\,fps, following an instruction for topology growth, fault recovery, console activation, and brand closure. Figure~\ref{fig:sup_worked_frames} shows sample frames; Table~\ref{tab:sup_worked} lists all fifteen scored rules and dependencies.

The output passes 3 of 4 Basic, 5 of 7 Advanced, and 2 of 4 Expert rules. It passes downstream recovery (B009) and recovery timing (E002), but fails console activation (B010), its threshold refinement (A005), and dependent ripple propagation (E003). Raw and effective verdicts coincide in this example, so gating introduces no additional score reduction:
\begin{align}
R&=10\frac{3}{4}+20\frac{5}{7}+70\frac{2}{4}=56.7857,\\
D&=100\frac{4+4+4+4+4+4+4}{35}=80,\\
S&=\tfrac12(D+R)=68.3929.
\end{align}
The score differs from the raw pass fraction, $10/15$.

\subsection{Judge instructions and validation}
The judge inspects all supplied views, evaluates temporal relations from ordered frames, and explains binary verdicts against each condition. Unsupported achievement may be marked ``not demonstrated'' without implying failure throughout unseen intervals. General judgments select a positive anchor, apply a defect ceiling, and state the boundary to the next anchor. Both distinguish observation limits from visible violations.
Responses record scores and evidence citations; General records each dimension's supported anchor, severity, and ceiling. Binary rule identities are validated before deterministic propagation. Schema and citation checks establish structural validity, while human comparisons assess preference agreement. The primary judge is Qwen3.8 Flash; accepted evaluation records also identify any fallback judge used at each stage.
\section{Agent Setup and Resource Accounting}
\label{sup:setup}

\subsection{Execution profiles}
Table~\ref{tab:sup_configs} summarizes reference execution configurations: native coding harnesses, high or maximum effort, context limits of approximately one million tokens, model-specific output limits, and an eight-hour timeout. Individual run settings may vary. Results compare model--harness systems.
\begin{table*}[tbp]
\centering
\caption{\textbf{Reference execution configurations.} Context and output columns give configured token budgets. Settings can vary across runs.}
\label{tab:sup_configs}
\small
\setlength{\tabcolsep}{3.3pt}
\renewcommand{\arraystretch}{1.12}
\begin{tabular*}{\textwidth}{@{\extracolsep{\fill}}llllrr@{}}
\toprule
Model & Harness & Version & Effort & Context & Output limit\\
\midrule
Claude Opus 5.5 & Claude Code & 2.1.257 & max & 1,000,000 & 128,000 \\
Claude Sonnet 5.5 & Claude Code & 2.1.257 & max & 1,000,000 & 128,000 \\
GPT-6 Astra & Codex & 0.114.0 & max & 1,050,000 & 128,000 \\
GPT-6.1 Sol & Codex & 0.114.0 & max & 1,050,000 & 128,000 \\
Gemini 4 Argon & Antigravity & 1.5.3 & high & 1,000,000 & 65,536 \\
DeepSeek-V4.1-Flash & DSH & 0.2.1-rc.5 & max & 1,048,576 & 393,216 \\
Kimi K3.1 Pro & Kimi Code & 2.4.0 & high & 1,048,573 & 131,072 \\
HY4 & Codex & 0.114.0 & high & 1,048,576 & 65,536 \\
GPT-5.6 Sol & Codex & 0.114.0 & max & 1,050,000 & 128,000 \\
Qwen3.8 Max & Codex & 0.114.0 & xhigh & 1,000,000 & 131,072 \\
GLM-5.3 Flash & ZCode & 0.17.0 & high & 1,000,000 & 131,072 \\
\bottomrule
\end{tabular*}
\end{table*}

The evaluated artifacts comprise 616 Blender, 209 Three.js, 55 Remotion, 344 HyperFrames, 31 Python 2D, and 10 JavaScript/Canvas implementations. All contribute to the benchmark aggregates. The rendering stack can reflect an agent's choices and is not randomly assigned.

\subsection{Calls, context, and cumulative usage}
\begin{table}[tbp]
\centering
\caption{\textbf{Mean resource use per task.} Calls count outer tool invocations. Tokens are cumulative across retained requests, in millions; input includes reported cached tokens. These totals follow trajectory accounting rather than complete billing.}
\label{tab:sup_usage}
\small
\setlength{\tabcolsep}{3.3pt}
\renewcommand{\arraystretch}{1.12}
\begin{tabular*}{\columnwidth}{@{\extracolsep{\fill}}lrrrr@{}}
\toprule
Model & Calls & Input & Output & Total\\
\midrule
Claude Opus 5.5 & 194.7 & 59.613 & 0.465 & 60.078 \\
Claude Sonnet 5.5 & 260.1 & 83.832 & 0.734 & 84.566 \\
GPT-6 Astra & 78.7 & 10.489 & 0.101 & 10.591 \\
GPT-6.1 Sol & 99.2 & 13.018 & 0.138 & 13.156 \\
Gemini 4 Argon & 103.1 & 10.238 & 0.148 & 10.386 \\
DeepSeek-V4.1-Flash & 228.8 & 63.278 & 0.355 & 63.633 \\
Kimi K3.1 Pro & 165.8 & 17.067 & 0.089 & 17.155 \\
HY4 & 131.8 & 18.303 & 0.168 & 18.471 \\
GPT-5.6 Sol & 109.9 & 12.857 & 0.087 & 12.945 \\
Qwen3.8 Max & 159.3 & 29.859 & 0.230 & 30.090 \\
GLM-5.3 Flash & 296.2 & 58.639 & 0.266 & 58.905 \\
\bottomrule
\end{tabular*}
\end{table}
Each outer tool call counts once, including failed calls; commands within a shell wrapper add no further calls. Each turn corresponds to one retained model response. For trajectory $i$, cumulative token use sums normalized input and output counts over all retained requests $q$:
\begin{equation}
T_i=\sum_q (I_{iq}+O_{iq}).
\end{equation}
Input includes reported cache reads and writes; reasoning already included in output is not counted again. Final cumulative session counters contribute once. Reusing context increases cumulative usage without increasing the size of an individual context window. Across 175,174 retained usage units, the largest recorded input is 880,763 tokens, and the largest input plus actual output is 881,524.

Retained records contain 210,160 outer calls and 43.697 billion cumulative tokens. Billing may also include failed requests or responses that were not forwarded.

\subsection{Cost estimation}
The cost plot uses the standard-price snapshot of 13 November 2026 and assumes ideal reuse of cached prefixes. At a cold start, cached input $C_1=0$; within a continuous segment with nondecreasing input length, $C_t=I_{t-1}$ and new input is $I_t-C_t$. A reduction in context length or an identified context or session discontinuity resets the segment. Prefix reuse is assumed, with no simulation of eviction, expiry, or provider routing and no measured cache-hit rate.

Costs combine uncached input, cache reads and writes, and output at the applicable rates, including long-context tiers. Uncertain cache modes or lifetimes yield price intervals, whose midpoints are plotted. The snapshot documents all rates and sources, including five researcher-supplied entries and Gemini's assumed standard rate scheduled for 1 December 2026. CNY prices use the ECB reference conversion of 12 November. Estimates exclude taxes, subscriptions, rendering compute, and external tool services.
\section{Human Preference Agreement}
\label{sup:human}

We analyze 698 filtered within-task video pairs across 103 tasks and all eleven benchmark models. Both human judgments agree on a strict preference for each pair, and the absolute score gaps for Rubrics, General, and Overall all exceed an exploratory margin threshold to exclude near ties (Section~\ref{sec:human_alignment}). For each score, agreement is the fraction of pairs in which the higher-scoring video matches the shared human preference. We estimate 95\% intervals using 20,000 task-cluster bootstrap draws stratified by 2D/3D.

Table~\ref{tab:sup_human} reports pair-weighted agreement rates of 83.09\%, 86.39\%, and 83.67\% for Rubrics, General, and Overall, respectively. To assess sensitivity to unequal comparison counts per task, we also average agreement within each task and then weight tasks equally. Overall agreement on this subset is 82.71\% under equal task weighting, within one percentage point of the pair-weighted estimate.

\begin{table*}[tp]
\centering
\caption{\textbf{Human preference agreement.} Pair-weighted agreement (\%) on 698 filtered comparisons across 103 tasks and all eleven benchmark models. Brackets give 95\% task-bootstrap intervals conditional on this selected subset.}
\label{tab:sup_human}
\small\setlength{\tabcolsep}{6pt}\renewcommand{\arraystretch}{1.12}
\begin{tabular*}{\textwidth}{@{\extracolsep{\fill}}lrrccc@{}}
\toprule
Comparison set & Pairs & Tasks & Rubrics & General & Overall \\
\midrule
Filtered comparisons & 698 & 103 & 83.09 & 86.39 & 83.67 \\
\quad 95\% task-bootstrap interval & & & [79.65, 86.40] & [83.56, 89.19] & [80.42, 86.84] \\
\bottomrule
\end{tabular*}
\end{table*}
\section{Extended Results and Sensitivity Analyses}
\label{sup:results}

\subsection{Complete profiles}
Tables~\ref{tab:sup_diagnostics} and~\ref{tab:sup_quality} summarize 1,265 model--task outputs across nine diagnostic categories and seven quality dimensions. Diagnostic rates pool equally weighted rules within each category; quality means average task-level ratings. The 348 unclassified rules contribute only to Rubrics.
\begin{table*}[tbp]
\centering
\caption{\textbf{Diagnostic performance.} Effective criterion pass rates (\%) pooled within each category. Abbreviations are defined in Table~\ref{tab:sup_inventory}. The bottom rows give the shared counts of scored rules and distinct tasks contributing to each diagnostic category.}
\label{tab:sup_diagnostics}
\small
\setlength{\tabcolsep}{3.3pt}
\renewcommand{\arraystretch}{1.12}
\begin{tabular*}{\textwidth}{@{\extracolsep{\fill}}lrrrrrrrrr@{}}
\toprule
 & \multicolumn{3}{c}{Structural Kinematics} & \multicolumn{3}{c}{Causal Interaction} & \multicolumn{3}{c}{Scene Presentation} \\
\cmidrule(lr){2-4}\cmidrule(lr){5-7}\cmidrule(lr){8-10}
Model & HA & HM & AM & PD & SC & DK & AA & ME & VL\\
\midrule
Claude Opus 5.5 & 84.75 & 78.95 & 61.94 & 47.29 & 74.44 & 84.91 & 81.01 & 61.36 & 74.44 \\
Claude Sonnet 5.5 & 72.88 & 68.42 & 59.70 & 50.25 & 67.78 & 80.19 & 70.89 & 60.80 & 75.94 \\
GPT-6 Astra & 86.44 & 36.84 & 57.46 & 40.89 & 70.00 & 79.25 & 72.15 & 51.70 & 74.44 \\
GPT-6.1 Sol & 77.97 & 31.58 & 55.22 & 43.84 & 60.00 & 75.47 & 65.82 & 50.00 & 70.68 \\
Gemini 4 Argon & 64.41 & 42.11 & 35.82 & 47.29 & 56.11 & 73.58 & 63.29 & 57.39 & 74.44 \\
DeepSeek-V4.1-Flash & 55.93 & 21.05 & 43.28 & 35.96 & 52.22 & 76.42 & 63.29 & 46.02 & 60.15 \\
Kimi K3.1 Pro & 69.49 & 42.11 & 53.73 & 36.95 & 55.56 & 74.53 & 62.03 & 44.89 & 66.17 \\
HY4 & 44.07 & 10.53 & 36.57 & 31.03 & 36.67 & 63.21 & 62.03 & 46.59 & 64.66 \\
GPT-5.6 Sol & 59.32 & 10.53 & 32.84 & 32.02 & 44.44 & 63.21 & 55.70 & 36.93 & 53.38 \\
Qwen3.8 Max & 35.59 & 21.05 & 35.07 & 24.14 & 38.89 & 54.72 & 64.56 & 39.20 & 56.39 \\
GLM-5.3 Flash & 23.73 & 0.00 & 19.40 & 24.63 & 23.33 & 44.34 & 54.43 & 29.55 & 43.61 \\
\midrule
Rules & 59 & 19 & 134 & 203 & 180 & 106 & 79 & 176 & 133 \\
Distinct tasks & 32 & 10 & 58 & 79 & 86 & 47 & 43 & 69 & 70 \\
\bottomrule
\end{tabular*}
\end{table*}
\begin{table*}[tbp]
\centering
\caption{\textbf{General-quality profiles.} Each dimension entry averages 115 integer ratings on the 1--5 scale. RF: rendering and form; DC: design and composition; CS: subject/scene consistency; MQ: motion quality; TC: temporal/content coherence; CV: camera/viewpoint; PC: pacing/closure. General score $D$ is the mean of the seven dimension ratings, rescaled to a maximum of 100.}
\label{tab:sup_quality}
\small
\setlength{\tabcolsep}{3.3pt}
\renewcommand{\arraystretch}{1.12}
\begin{tabular*}{\textwidth}{@{\extracolsep{\fill}}lrrrrrrrr@{}}
\toprule
Model & RF & DC & CS & MQ & TC & CV & PC & $D$\\
\midrule
Claude Opus 5.5 & 3.68 & 3.81 & 3.83 & 3.24 & 3.88 & 3.78 & 3.69 & 74.01 \\
Claude Sonnet 5.5 & 3.67 & 3.69 & 3.81 & 3.23 & 3.83 & 3.69 & 3.61 & 72.94 \\
GPT-6 Astra & 3.67 & 3.80 & 3.85 & 3.19 & 3.90 & 3.74 & 3.62 & 73.64 \\
GPT-6.1 Sol & 3.57 & 3.75 & 3.81 & 3.13 & 3.79 & 3.62 & 3.58 & 72.12 \\
Gemini 4 Argon & 3.46 & 3.48 & 3.57 & 2.95 & 3.63 & 3.47 & 3.27 & 68.05 \\
DeepSeek-V4.1-Flash & 3.55 & 3.66 & 3.67 & 3.03 & 3.69 & 3.56 & 3.47 & 70.36 \\
Kimi K3.1 Pro & 3.49 & 3.62 & 3.72 & 2.97 & 3.74 & 3.56 & 3.48 & 70.21 \\
HY4 & 3.29 & 3.43 & 3.56 & 2.92 & 3.63 & 3.44 & 3.33 & 67.43 \\
GPT-5.6 Sol & 3.23 & 3.38 & 3.53 & 2.87 & 3.57 & 3.37 & 3.36 & 66.61 \\
Qwen3.8 Max & 3.00 & 3.10 & 3.31 & 2.75 & 3.28 & 3.12 & 3.10 & 61.91 \\
GLM-5.3 Flash & 2.75 & 2.87 & 3.00 & 2.42 & 2.89 & 2.84 & 2.77 & 55.80 \\
\bottomrule
\end{tabular*}
\end{table*}
Category coverage varies: Physical Dynamics spans 203 rules on 79 tasks, whereas Hair Modeling contains 19 rules on ten tasks. A single verdict therefore changes the Hair Modeling rate by 5.26 points. Motion quality has the lowest mean General rating for all eleven evaluated models.

\subsection{Completion and score sensitivity}
\label{sup:score_sensitivity}
\begin{figure*}[tp]
\centering
\includegraphics[width=\textwidth]{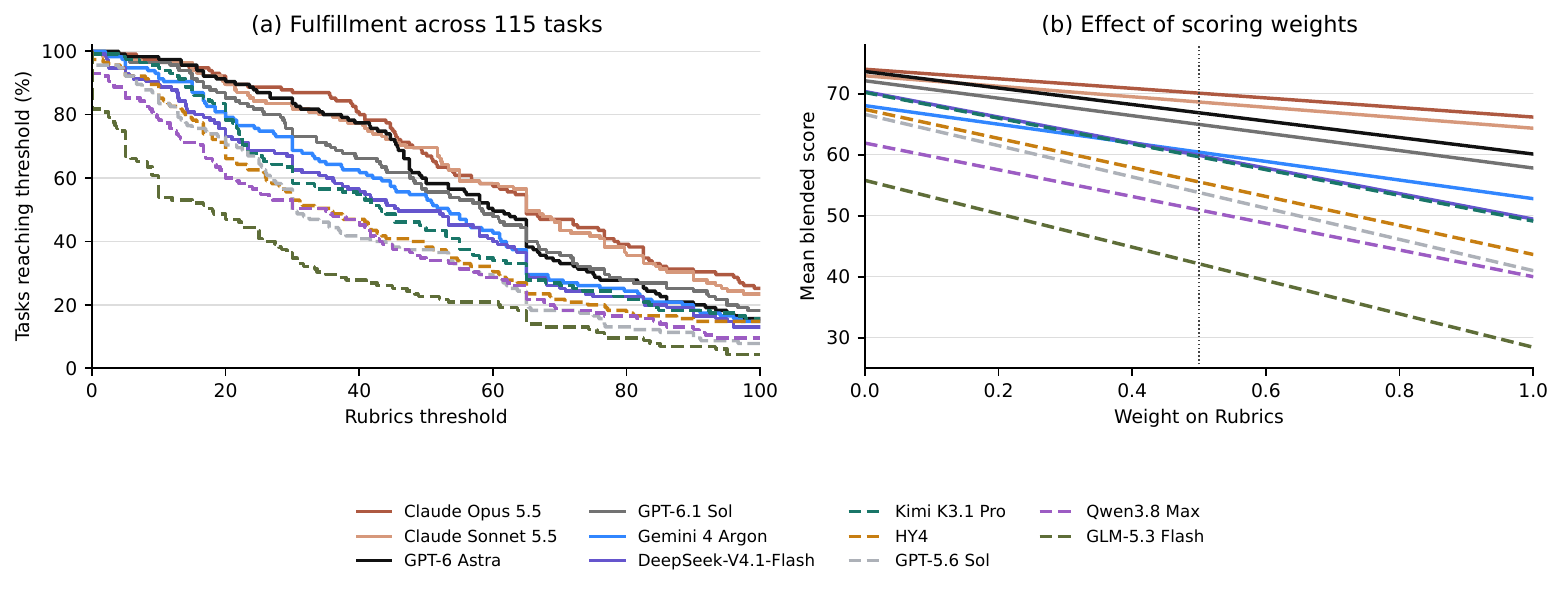}
\caption{\textbf{Completion and score-weight sensitivity.} Left: fraction of tasks reaching each Rubrics threshold. Right: mean $\lambda R+(1-\lambda)D$ as the Rubrics weight varies; the dotted line marks the benchmark's primary equal-weight setting, $\lambda=0.5$.}
\label{fig:sup_sensitivity}
\end{figure*}

Figure~\ref{fig:sup_sensitivity}(a) plots the fraction of tasks whose Rubrics score reaches threshold $t$; Table~\ref{tab:sup_weights} gives counts at 80, 90, and 100. Opus reaches these thresholds on 45, 36, and 29 tasks, respectively, leaving at least one scored requirement unmet on 86/115 tasks. Completion counts need not follow mean-score ranks: GPT-6.1 Sol completes 21 tasks versus Astra's 18. A score of 100 indicates that every scored effective rule passes; properties outside the rubric set remain untested.

\begin{table*}[tbp]
\centering
\caption{\textbf{Tier-weight sensitivity and task completion.} Weight profiles list the Basic/Advanced/Expert shares; cells report Overall scores with ranks in parentheses, keeping General fixed. The last three columns count tasks meeting each Rubrics threshold, out of 115.}
\label{tab:sup_weights}
\small
\setlength{\tabcolsep}{3.3pt}
\renewcommand{\arraystretch}{1.12}
\begin{tabular*}{\textwidth}{@{\extracolsep{\fill}}lrrrrrr@{}}
\toprule
Model & 10/20/70 & 20/30/50 & Equal thirds & $R{\geq}80$ & $R{\geq}90$ & $R{=}100$\\
\midrule
Claude Opus 5.5 & 70.09 (1) & 72.54 (1) & 74.83 (1) & 45 & 36 & 29 \\
Claude Sonnet 5.5 & 68.64 (2) & 70.81 (2) & 72.91 (2) & 42 & 35 & 27 \\
GPT-6 Astra & 66.88 (3) & 69.74 (3) & 72.49 (3) & 32 & 24 & 18 \\
GPT-6.1 Sol & 64.97 (4) & 67.70 (4) & 70.35 (4) & 32 & 29 & 21 \\
Gemini 4 Argon & 60.42 (5) & 63.03 (6) & 65.70 (7) & 28 & 23 & 17 \\
DeepSeek-V4.1-Flash & 59.90 (6) & 62.95 (7) & 65.95 (6) & 26 & 22 & 15 \\
Kimi K3.1 Pro & 59.67 (7) & 63.09 (5) & 66.45 (5) & 26 & 21 & 18 \\
HY4 & 55.54 (8) & 58.38 (8) & 61.31 (8) & 21 & 18 & 17 \\
GPT-5.6 Sol & 53.80 (9) & 56.96 (9) & 60.16 (9) & 15 & 13 & 9 \\
Qwen3.8 Max & 50.96 (10) & 53.48 (10) & 56.07 (10) & 19 & 15 & 11 \\
GLM-5.3 Flash & 42.13 (11) & 44.12 (11) & 46.13 (11) & 11 & 8 & 5 \\
\bottomrule
\end{tabular*}
\end{table*}
\noindent\textbf{Score-range alignment.}
General spans 20--100, whereas Rubrics spans 0--100. To assess sensitivity to this difference, we rescale General as $D_0=100(D-20)/80$, mapping its endpoints to 0 and 100. After averaging over tasks, $D_0>R$ for all eleven models. The model-averaged means are 60.58 and 50.27, respectively, leaving a gap of 10.31 points. The aligned ranges do not imply that the two metrics measure capability in interchangeable units.

\begin{samepage}
\noindent\textbf{Score mixtures and tier budgets.}
Figure~\ref{fig:sup_sensitivity}(b) varies the Rubrics weight $\lambda$ in $S^{(\lambda)}=\lambda R+(1-\lambda)D$. Opus ranks first throughout; Sonnet and Astra exchange positions when General receives greater weight. The alternative tier budgets in Table~\ref{tab:sup_weights} preserve the top four positions but move Kimi from seventh to fifth. We test scoring sensitivity without fitting weights to human preferences.\par
\end{samepage}

\noindent\textbf{Task versus component weighting.}
The primary mean weights all 115 tasks equally. Equal weighting of the 2D and 3D means preserves all eleven ranks (Table~\ref{tab:sup_aggregation}) and narrows the Opus--Sonnet gap from 1.45 to 0.33 points.
\begin{table*}[tbp]
\centering
\caption{\textbf{Sensitivity to task and component weighting.} The primary Overall score averages all 115 tasks equally. Equal component weighting averages the 2D and 3D means. Both aggregation schemes yield the same model ranking shown here.}
\label{tab:sup_aggregation}
\small
\setlength{\tabcolsep}{3.3pt}
\renewcommand{\arraystretch}{1.12}
\begin{tabular*}{\textwidth}{@{\extracolsep{\fill}}lrrrrr@{}}
\toprule
Model & Task mean & 2D mean & 3D mean & Component mean & Rank\\
\midrule
Claude Opus 5.5 & 70.09 & 73.38 & 68.34 & 70.86 & 1 \\
Claude Sonnet 5.5 & 68.64 & 76.72 & 64.33 & 70.53 & 2 \\
GPT-6 Astra & 66.88 & 70.84 & 64.76 & 67.80 & 3 \\
GPT-6.1 Sol & 64.97 & 66.98 & 63.90 & 65.44 & 4 \\
Gemini 4 Argon & 60.42 & 69.80 & 55.42 & 62.61 & 5 \\
DeepSeek-V4.1-Flash & 59.90 & 68.43 & 55.36 & 61.89 & 6 \\
Kimi K3.1 Pro & 59.67 & 66.95 & 55.78 & 61.37 & 7 \\
HY4 & 55.54 & 66.88 & 49.49 & 58.19 & 8 \\
GPT-5.6 Sol & 53.80 & 62.43 & 49.21 & 55.82 & 9 \\
Qwen3.8 Max & 50.96 & 63.75 & 44.14 & 53.95 & 10 \\
GLM-5.3 Flash & 42.13 & 60.81 & 32.16 & 46.49 & 11 \\
\bottomrule
\end{tabular*}
\end{table*}

\subsection{Paired task uncertainty}
Table~\ref{tab:sup_paired} estimates paired score differences from 20,000 task-bootstrap draws (seed 20261123), resampling within 2D and 3D to preserve their 40/75 task counts. Percentile intervals describe sensitivity to the observed task sample. With one output per model--task pair, they do not estimate variation across repeated generations.
The Opus--Sonnet difference is 1.45 points with an interval of $[-1.61,4.54]$; the DeepSeek--Kimi difference is 0.24 with $[-3.32,3.73]$. Thus, observed ranks need not indicate clear separation between adjacent systems. These intervals are exploratory and unadjusted for multiple comparisons. Grouped means also require care: instruction specificity, output duration, and the rendering stack covary with task content, so their causal effects cannot be isolated from these comparisons.
\twocolumn[{%
\begin{minipage}{\textwidth}
{
\captionsetup{hypcap=false}
\centering
\captionof{table}{\textbf{Paired differences in Overall.} Gaps subtract the second model from the first. The 95\% percentile intervals use 20,000 paired task-bootstrap draws, preserving the 40/75 component counts; they describe task-sample sensitivity, not repeated-generation variability, and are unadjusted for multiple comparisons. W/T/L gives task-level wins, ties, and losses for the first model.}
\label{tab:sup_paired}
\small
\setlength{\tabcolsep}{3.3pt}
\renewcommand{\arraystretch}{1.12}
\begin{tabular*}{\textwidth}{@{\extracolsep{\fill}}lrrr@{}}
\toprule
Model pair & Mean gap & 95\% interval & W/T/L\\
\midrule
Claude Opus 5.5 / Claude Sonnet 5.5 & 1.45 & [-1.61, 4.54] & 61/5/49 \\
Claude Opus 5.5 / GPT-6 Astra & 3.22 & [0.04, 6.33] & 64/3/48 \\
Claude Sonnet 5.5 / GPT-6 Astra & 1.77 & [-1.50, 4.94] & 61/2/52 \\
GPT-6 Astra / GPT-6.1 Sol & 1.90 & [-1.07, 4.95] & 62/3/50 \\
Gemini 4 Argon / DeepSeek-V4.1-Flash & 0.52 & [-2.91, 4.01] & 54/2/59 \\
DeepSeek-V4.1-Flash / Kimi K3.1 Pro & 0.24 & [-3.32, 3.73] & 60/3/52 \\
\bottomrule
\end{tabular*}
}
\vspace{0.8\baselineskip}
\section{Qualitative Cases and Failure Trajectories}
\label{sup:cases}
\centering
\includegraphics[width=.80\textwidth]{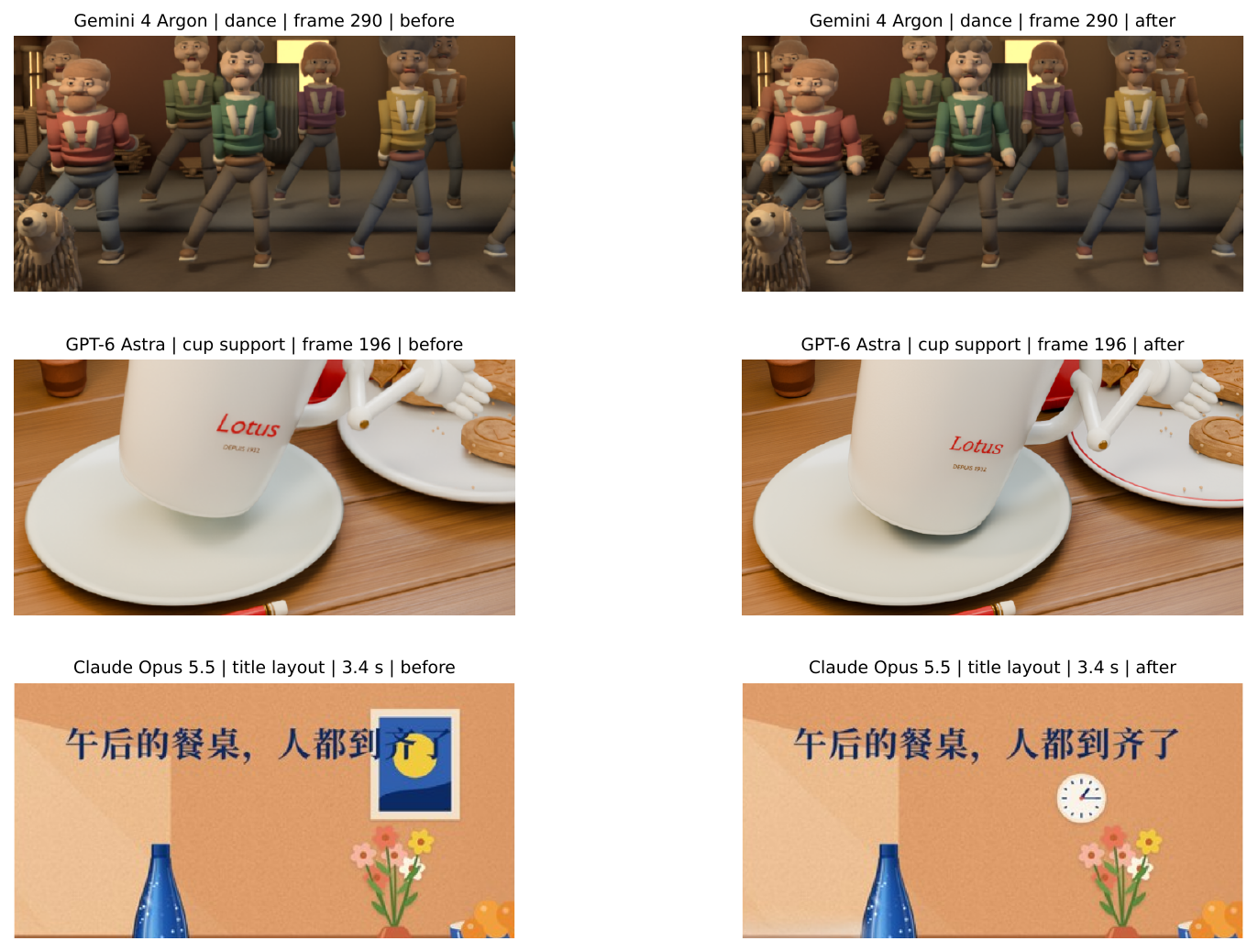}
\captionsetup{hypcap=false}
\captionof{figure}{\textbf{Revisions following visual inspection.} Matched views show changes in forearm orientation, cup seating, and title layout during agent execution. The cup comparison concerns support geometry because resolution differs.}
\label{fig:sup_cases}
\vspace{0.2\baselineskip}
\end{minipage}%
}]

\noindent\textbf{Dance.}
Gemini adjusts shoulder and elbow rotations to bring forearms forward at frame 290. The final output still fails arm--step coupling and shoulder--hip counterrotation, distinguishing pose correction from coordinated motion.

\newpage
\noindent\textbf{Cup support.}
Astra lowers the cup base's vertical coordinate from 0.205 to 0.061; frame 196 shows a smaller support gap. This geometric change alone does not establish that contact remains continuous throughout the motion.

\noindent\textbf{Title layout.}
Opus replaces a framed print with a smaller clock placed lower in the scene. At 3.4\,s, the opening title has clearer separation while its content is preserved.

\twocolumn[{%
\begin{minipage}{\textwidth}
\subsection{Verifiable task requirements}
\centering
\includegraphics[width=\textwidth]{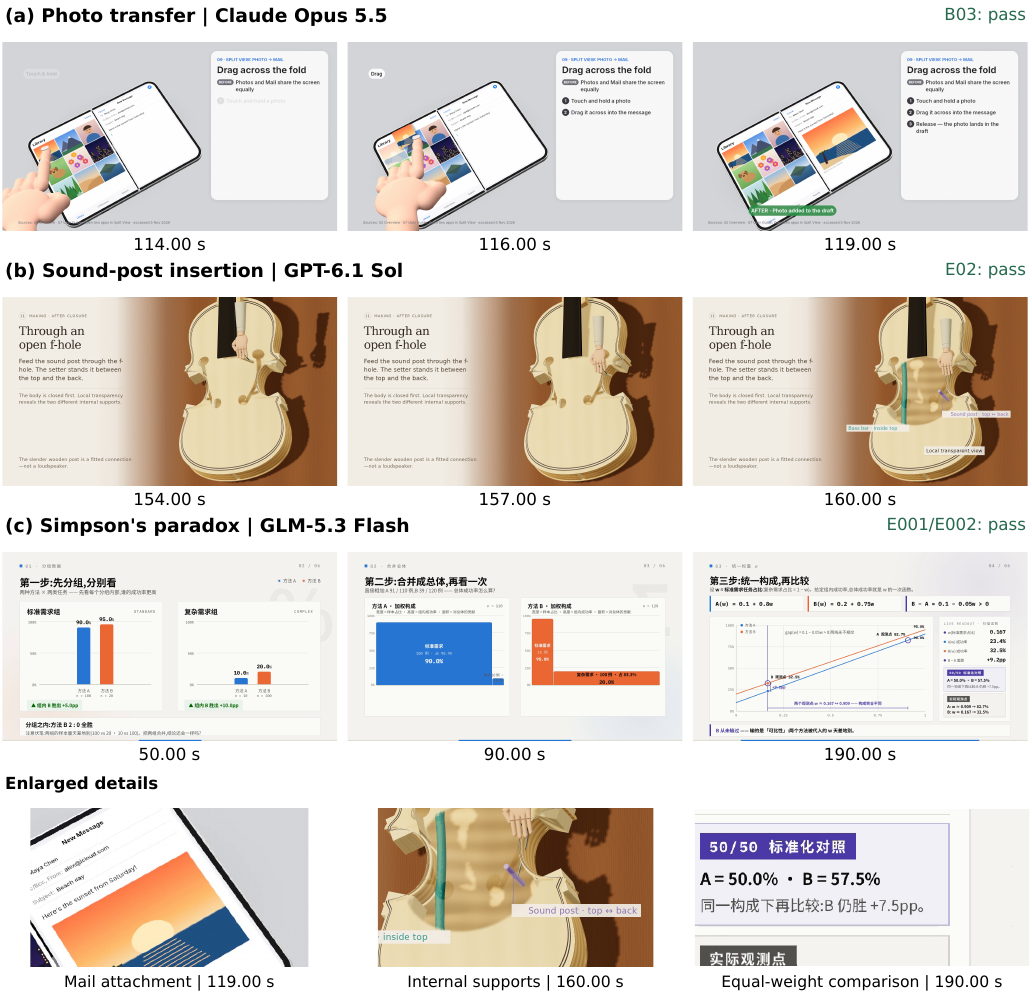}
\captionsetup{hypcap=false}
\captionof{figure}{\textbf{Interaction, assembly, and quantitative reasoning.} Timestamps identify frames; abbreviated labels give rubric outcomes. Enlarged crops highlight the transferred photo, internal supports, and equal-weight comparison.}
\label{fig:sup_task_cases}
\vspace{0.4\baselineskip}
\raggedright
\noindent\textbf{Photo transfer.}
Opus moves a selected photograph from the gallery into a Mail draft, where it remains after release. This source--transfer--destination sequence satisfies the completed-interaction criterion (B03).\par
\noindent\textbf{Sound-post insertion.}
Sol places the sound post after body closure, then uses a transparent view to distinguish it from the bass bar. E02 assesses both the insertion sequence and the sound post's final supporting position.\par
\noindent\textbf{Simpson's paradox.}
GLM connects group rates and sample weights to two success-rate functions. B remains superior at equal weights; different observed weights explain the aggregate reversal (E001/E002).\par
\vspace{0.3\baselineskip}
\end{minipage}%
}]

\twocolumn[{%
\begin{minipage}{\textwidth}
\subsection{Structural and temporal failures}
\centering
\includegraphics[width=\textwidth]{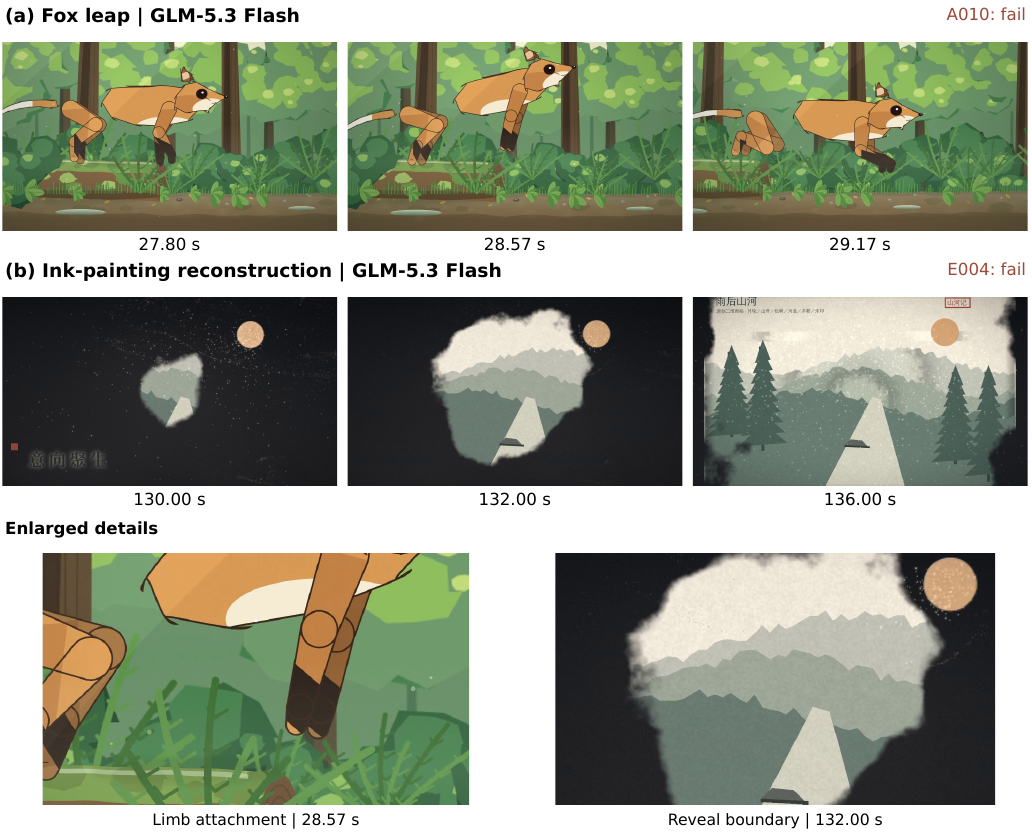}
\captionsetup{hypcap=false}
\captionof{figure}{\textbf{Concrete failures in character motion and material effects.} The fox's hindquarters separate from the torso during the leap. An expanding reveal exposes the landscape, failing the required particle-to-painting assembly. Enlarged crops highlight both defects.}
\label{fig:sup_failure_cases}
\vspace{0.3\baselineskip}
\end{minipage}%
}]

\noindent\textbf{Fox leap.}
The body rises while the hindquarters lag behind, opening a conspicuous gap during the leap. This directly illustrates the failed requirement for continuous limb attachment and articulation (A010), despite the otherwise recognizable forest setting and character design.

\noindent\textbf{Ink-painting reconstruction.}
The landscape appears through a widening window from 130 to 136\,s. The target requires dispersed particles to return along guided paths and progressively reconstruct the composition. Revealing the painting leaves that temporal relation unmet (E004).

\newpage
\section{Scope and Reproducibility}
\label{sup:limits}
This challenge set reflects pilot performance and model--harness differences. Finite sampling, conditional human comparisons, and small diagnostic categories constrain interpretation; usage associations and revision cases do not establish causal gains in benchmark performance.

Reproducibility materials include benchmark tasks and rubrics, output identifiers, evaluation interfaces, analysis data, and plotting scripts. Reproduction uses the 10/20/70 tier budgets, seven General ratings, and equal weighting of 115 tasks; final diagnostic labels define category denominators. Individual judgments depend on the original evidence and judge configuration; ungated rule verdicts cannot be recovered from the effective outcomes alone.

\end{document}